\documentclass[]{bytedance_seed}

\usepackage[toc,page,header]{appendix}

\usepackage{minitoc}

\usepackage{amsmath,amssymb}
\usepackage{tikz}
\usetikzlibrary{arrows.meta,positioning,calc,fit,backgrounds}
\usepackage{enumitem}
\usepackage{url}
\usepackage{marvosym}
\newcommand{\corrauthicon}{\text{\Letter}}

\title{Task Vector Reuse Along Pre-Training Trajectories: Predicting and Accelerating Post-Training Evaluation}

\affiliation[1]{Peking University}
\affiliation[2]{ByteDance Seed}
\affiliation[3]{ByteDance}

\contribution[]{\hyperref[sec:contributions]{Full author list in Contributions}}

\abstract{Evaluating the post-training potential of checkpoints along a pre-training trajectory can require a separate supervised fine-tuning (SFT) run for every checkpoint, followed by downstream evaluation. We call this procedure SFT-then-Eval, and it can be costly when many checkpoints are considered. We study task vector reuse as a lower cost alternative, transferring the task vector from an anchor checkpoint to other checkpoints along the same pre-training trajectory. Across four trajectories of different pre-training settings, we find that task vector transfer can equip pre-training checkpoints with post-training capabilities. However, the score gap from SFT-then-Eval tends to grow as the target moves farther from the anchor, while checkpoint ranking consistency generally improves with later anchors. Our analysis of model weight patterns finds that the task vector is nearly orthogonal to the pre-training weight change, its norm varies little across checkpoints, and task vectors from later checkpoints cluster more closely in parameter space. Under the assumption that parameter space proximity reflects benchmark performance similarity, these patterns are consistent with the observed results. We further explore two strategies with distinct objectives. PCA-guided task vector correction improves prediction accuracy when reusing task vectors and yields results closest to SFT-then-Eval among five correction baselines. Continued SFT from a target checkpoint initialized with a transferred task vector reduces training compute, approaching SFT-then-Eval results with only 22\% of the full SFT compute on average. It also improves checkpoint ranking consistency from 0.39 to 0.43 compared with direct task vector transfer.}

\date{\today}

\begin{document}
\maketitle

\section{Introduction}
A pre-training run produces a sequence of checkpoints, each of which may be adapted for downstream use~\citep{biderman2023pythia,groeneveld2024olmo}. Assessing their post-training potential requires understanding how they would perform after a specified adaptation procedure, such as supervised fine-tuning (SFT)~\citep{ouyang2022training}. Direct evaluation of base checkpoints on benchmarks~\citep{hendrycks2020measuring} measures their current performance, but pre-training indicators do not always reliably predict fine-tuning outcomes, and checkpoint rankings can change after SFT~\citep{zeng2025can,maskey2026good}. A direct assessment therefore applies the same SFT recipe independently to each checkpoint and evaluates the resulting models. We call this procedure SFT-then-Eval. Repeating it across a pre-training trajectory is costly, especially when checkpoints are evaluated frequently or multiple SFT recipes are considered.

\begin{figure}[t]
\centering
\includegraphics[width=\textwidth]{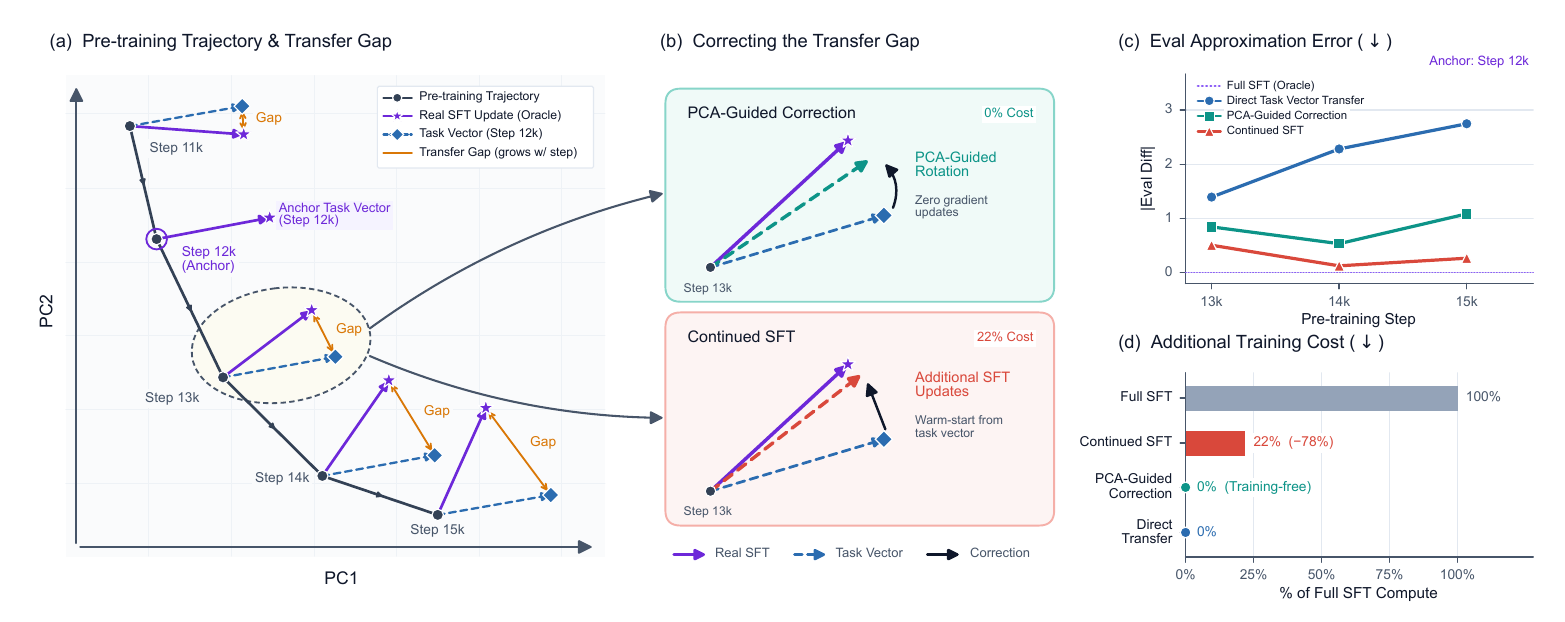}
\caption{Overview of task vector reuse and its refinements. (a) Pre-training checkpoints and their associated pre-training, SFT, and task vector updates projected onto the first two principal components. (b) Illustration of PCA-guided task vector correction and continued SFT from a target checkpoint initialized with a transferred task vector. (c) Absolute score differences from SFT-then-Eval (lower is better) across target checkpoints, using the checkpoint at step 12,000 as the anchor. SFT-then-Eval means that each target checkpoint is independently fine-tuned with the same recipe and then evaluated. (d) Additional training costs relative to full SFT (100\%).}
\label{fig:overview}
\end{figure}

To reduce this evaluation cost, task vector reuse is a promising direction. A task vector is the parameter difference between an SFT model and its corresponding pre-training checkpoint~\citep{ilharco2022editing}. Applying an anchor checkpoint's task vector to another checkpoint along the same pre-training trajectory may provide a low-cost approximation to its SFT result. Figure~\ref{fig:overview}(a) illustrates this task vector reuse setup.
Prior work has shown that transferring task vectors across model versions can improve target scores and provide a stronger initialization for further fine-tuning~\citep{lin2025efficient,rinaldi2025update}. However, when evaluating checkpoints along a pre-training trajectory, improving a target checkpoint's score over its pre-training checkpoint is not enough. The key question is: \textit{How can we estimate the post-training benchmark scores and relative checkpoint rankings across the trajectory without fine-tuning every checkpoint?}

We study task vector reuse across four distinct pre-training trajectories that vary in pre-training corpus, SFT recipe, learning rate schedule, and model merging setting~\citep{li2026model}. Extensive evaluations reveal three phenomena: (a) Task vector transfer is effective, allowing pre-training checkpoints to express downstream capabilities typically observed after SFT. (b) With the anchor checkpoint fixed, the difference in benchmark scores between task vector transfer and SFT-then-Eval tends to grow as the target moves farther along the pre-training trajectory. (c) Checkpoint ranking consistency generally improves when the anchor checkpoint is taken from a later pre-training step.
To understand these phenomena, we analyze model weight patterns across the four trajectories.
Our weight analysis reveals three interesting patterns. 
First, the task vector is nearly orthogonal to the pre-training weight change.
Second, task vector norms vary little across checkpoints, while the cosine similarity between task vectors generally decreases as the distance between their checkpoints increases. 
Third, task vectors become closer to one another in parameter space at later pre-training steps.
Under the strong assumption that models closer in parameter space tend to have more similar benchmark performance, these weight patterns are consistent with our experimental observations.

Motivated by these weight patterns, we explore two strategies with different objectives: improving the accuracy of task vector based prediction and accelerating SFT on the target checkpoint.
Figure~\ref{fig:overview}(b) illustrates both strategies.
The first aims to improve the accuracy of task vector reuse in predicting SFT-then-Eval results.
We use historical task vector changes to correct the anchor task vector. Specifically, we project the latest task vector change onto the leading principal direction identified by PCA~\citep{jolliffe2016principal} and use the projected change to adjust the anchor task vector.
Among the five correction baselines, PCA-guided task vector correction yields results closest to SFT-then-Eval.
The second aims to reduce the SFT compute needed to approach SFT-then-Eval results. We apply the task vector to the target pre-training checkpoint and continue SFT using the same recipe. In our experiment, this requires only 22\% of the full SFT compute on average. It also improves checkpoint ranking consistency from 0.39 to 0.43 compared with direct task vector transfer.

Our main contributions are:
\begin{itemize}[leftmargin=*]
    \item We characterize task vector reuse as a proxy for SFT-then-Eval across four pre-training settings. We examine how score differences and checkpoint ranking agreement vary with anchor choice and target separation, and relate these variations to task-vector geometry.
  \item We propose PCA-guided task vector correction to improve score approximation without additional training on the target checkpoint. By projecting the latest task-vector change onto the leading principal direction of historical task vectors, the method achieves the lowest mean absolute difference in overall scores among five compared methods in both evaluated settings.
  \item  We show that transferred task vectors provide effective initializations for continued SFT. Across nine anchor--target pairs in the code setting, the first evaluated checkpoints that match or exceed the SFT-then-Eval reference use an average of 22\% of the full target SFT step budget.
  
\end{itemize}

\section{Related Work}

\paragraph{Task Vector} 
Task arithmetic~\citep{ilharco2022editing} defines a task vector as the difference between a model's fine-tuned and pre-training parameters, and uses these vectors to edit and combine model capabilities.
When combining task vectors from multiple tasks, however, conflicting updates can lead to interference. TIES-Merging \citep{yadav2023ties} addresses this issue through trimming and sign selection, while TSV-Merge \citep{gargiulo2025task} decomposes updates into singular directions to manage interference.
Whereas these methods combine updates from different tasks, another line of work transfers a fine-tuning update from one model version to another.
Fine-tuning transfer applies an update from a source model version to a target version~\citep{lin2025efficient}, whereas TransFusion aligns task vectors through re-basin before transfer~\citep{rinaldi2025update}. Other methods learn cross-model alignments or reusable task-update representations~\citep{kawamoto2025cross,guofine}.
These methods primarily study task vector composition across tasks and transfer between model versions. 
In contrast, we study reuse along a pre-training trajectory and evaluate whether an anchor task vector can reproduce the SFT-then-Eval scores and checkpoint rankings of target checkpoints. 
We also investigate historical task vector changes for correcting the transferred update and use the transferred vector to initialize continued SFT.

\paragraph{Pre-training Checkpoint Evaluation} 
Evaluating pre-training checkpoints involves assessing not only their pre-training performance but also how well they adapt to downstream fine-tuning. This evaluation is challenging because downstream scores can fluctuate across pre-training checkpoints, and checkpoint rankings may change after subsequent training stages~\citep{nishida2025instability,maskey2026good}. Prior work has explored different signals for estimating fine-tuning performance. \citet{zeng2025can} use pre-training indicators, while \citet{munn2024bayesian} estimate checkpoint adaptability through downstream free energy. Other methods use probing signals, scaling laws, or fine-tuning dynamics, including probing-based prediction~\citep{zhu2022predicting}, Rectified Scaling Law~\citep{lin2024selecting}, LENSLLM~\citep{zeng2025lensllm}, and TuneAhead~\citep{luo2026tuneahead}. RuDE takes a response-based approach, assessing post-training potential through rubric-based response discrimination~\citep{li2026predicting}.

\section{Direct Task Vector Transfer Along Pre-training Trajectories}
\label{sec:direct-transfer}

We first study the performance of directly applying a task vector across pre-training trajectories. The four trajectories cover differences in pre-training corpus, SFT recipe, learning rate schedule, and model merging setting. We compare direct task vector transfer with independently applying the same SFT recipe to each target checkpoint, which we refer to as SFT-then-Eval. We then analyze the associated model weight patterns.

\subsection{Task Vector Transfer Formulation}
\label{sec:task-vector-formulation}

For a checkpoint at pre-training step $s$, let $\theta_s^{\mathrm{base}}$ denote its pre-training parameters, and let $\theta_s^{\mathrm{SFT}}$ denote the parameters after SFT. 
We define its task vector as the parameter difference between the SFT model and the corresponding pre-training checkpoint:
\begin{equation}
    \tau_s = \theta_s^{\mathrm{SFT}} - \theta_s^{\mathrm{base}}.
\end{equation}

Given an anchor checkpoint at step $a$ and a target checkpoint at step $t$, direct task vector transfer applies the anchor task vector to the target:
\begin{equation}
    \hat{\theta}_{t\mid{a}}^{\mathrm{SFT}} = \theta_t^{\mathrm{base}} + \tau_a.
\end{equation}

We denote the model weights after SFT of the checkpoint at step \(t\) by $\theta_t^{\mathrm{SFT}}$.
We compare their downstream benchmark scores, $\mathcal{M}(\theta_t^{\mathrm{SFT}})$ and $\mathcal{M}(\hat{\theta}_{t\mid{a}}^{\mathrm{SFT}})$, where $\mathcal{M}$ denotes the evaluation metric.

\subsection{Experimental Setup}
\label{sec:direct-task-vector-transfer-setup}

We evaluate task vector transfer in four settings, denoted as S1–S4 for brevity. Table~\ref{tab:exp_setup} summarizes the four evaluation settings. The step interval is the difference in pre-training steps between consecutive checkpoints, and the token interval is the corresponding difference in training tokens. Motivated by \citet{li2026model}, we include a checkpoint-merging setting to examine its effect on task vector transfer.
Specifically, S2 is derived from S1 by averaging a history of five checkpoints to produce each merged checkpoint. It contains five merged checkpoints, from step 7,000 to step 15,000 at intervals of 2,000 steps. 
S1 and S2 share the same model size, pre-training learning rate schedule, and SFT corpus.

\begin{table*}[h]
\centering
\small
\setlength{\tabcolsep}{4pt}
\begin{tabular}{cccccccc}
\hline
\shortstack[c]{\strut Setting\\[-2pt]\strut ID}
& \shortstack[c]{\strut Model\\[-2pt]\strut Size}
& \shortstack[c]{\strut Learning Rate\\[-2pt]\strut Schedule}
& \shortstack[c]{\strut SFT\\[-2pt]\strut Corpus}
& \shortstack[c]{\strut Number of\\[-2pt]\strut Checkpoints}
& \shortstack[c]{\strut Step Interval\\[-2pt]\strut(Total Range)}
& \shortstack[c]{\strut Token\\[-2pt]\strut Interval}
& \shortstack[c]{\strut Model\\[-2pt]\strut Merging} \\
\hline
\textbf{S1} & 2.5B & Cosine Decay & Code    & 15 & 1,000 (1,000--15,000) & 33B  & No  \\
\textbf{S2} & 2.5B & Cosine Decay & Code    & 5  & 2,000 (7,000--15,000) & 66B  & Yes \\
\textbf{S3} & 2.5B & Cosine Decay & General & 10 & 600 (300--5,700)      & 20B  & No  \\
\textbf{S4} & 2.5B & Constant     & General & 15 & 500 (500--7,500)      & 134B & No  \\
\hline
\end{tabular}
\caption{Summary of the four evaluation settings. The learning rate schedule refers to pre-training. Step intervals are reported in pre-training steps, with the first and last checkpoint steps shown in parentheses. Token intervals are reported in billions of tokens.}
\label{tab:exp_setup}
\end{table*}

\paragraph{Evaluation Benchmarks} To reduce variance in benchmark scores, we evaluate each item five times and report the average score across the five runs. 
For S1 and S2, whose SFT data focus on code, we evaluate the models on SWE-bench Verified~\citep{jimenez2024swe} and Multi-SWE-bench Flash \citep{zan2026multi}.
To reduce evaluation cost, we use a fixed sample of 100 instances from each benchmark across all checkpoints. 
For S3 and S4, whose SFT data are more general, we use a broader evaluation suite. We evaluate general knowledge with MMLU-Pro~\citep{wang2024mmlu}, SuperGPQA~\citep{du2026supergpqa}, and GPQA Diamond~\citep{rein2023gpqa}, and factuality with FActScore~\citep{min2023factscore}, SimpleQA~\citep{wei2024measuring}, and Chinese SimpleQA~\citep{he2025chinese}. We evaluate multilingual with MSQA~\citep{huang2026msqa}, instruction following with MultiChallenge~\citep{deshpande2025multichallenge}, reasoning with Omni-MATH~\citep{gao2025omni} and SUPERChem~\citep{zhao2025superchem}, and code with CodeSimpleQA~\citep{yang2025codesimpleqa}.

\paragraph{Anchor Checkpoint Selection} We select anchor checkpoints at regular intervals in each setting. In S1, anchors range from step 3,000 to 12,000 at intervals of 1,000 steps. In S2, they range from 7,000 to 15,000 at intervals of 2,000 steps. In S3, they range from 2,700 to 4,500 at intervals of 600 steps. In S4, they range from 2,000 to 7,000 at intervals of 500 steps.

\paragraph{Evaluation Metric.}
To quantify how closely direct task vector transfer reproduces SFT-then-Eval, we define the \textbf{absolute evaluation difference} as
\begin{equation}
D_{a,t}^{\mathrm{eval}}
=
\left|
\mathcal{M}\!\left(\hat{\theta}_{t\mid a}^{\mathrm{SFT}}\right)
-
\mathcal{M}\!\left(\theta_t^{\mathrm{SFT}}\right)
\right|,
\end{equation}
where $\mathcal{M}$ denotes the benchmark metric, $a$ is the anchor step, and $t$ is the target step. A lower $D_{a,t}^{\mathrm{eval}}$ indicates that direct task vector transfer more closely matches SFT-then-Eval on the same benchmark.

For a fixed anchor step $a$, let $\mathcal{T}_a$ denote the set of target steps. We define the transferred and SFT-then-Eval scores at target step $t$ as
\begin{equation}
s_{a,t}^{\mathrm{TV}}
=
\mathcal{M}\!\left(\hat{\theta}_{t\mid a}^{\mathrm{SFT}}\right),
\qquad
s_t^{\mathrm{SFT}}
=
\mathcal{M}\!\left(\theta_t^{\mathrm{SFT}}\right).
\end{equation}
Let
\begin{equation}
\mathcal{P}_a
=
\left\{
(t_i,t_j) \,\middle|\,
t_i,t_j \in \mathcal{T}_a,\;
t_i < t_j,\;
s_{t_i}^{\mathrm{SFT}} \ne s_{t_j}^{\mathrm{SFT}}
\right\}
\end{equation}
be the set of target checkpoint pairs with distinct SFT-then-Eval scores. The \textbf{checkpoint ranking consistency} is defined as the fraction of these pairs whose relative ordering agrees between task vector transfer and SFT-then-Eval:
\begin{equation}
C_a^{\mathrm{rank}}
=
\frac{1}{|\mathcal{P}_a|}
\sum_{(t_i,t_j)\in\mathcal{P}_a}
\mathbb{I}
\left[
\left(s_{a,t_i}^{\mathrm{TV}}-s_{a,t_j}^{\mathrm{TV}}\right)
\left(s_{t_i}^{\mathrm{SFT}}-s_{t_j}^{\mathrm{SFT}}\right)
> 0
\right],
\end{equation}
where $\mathbb{I}[\cdot]$ is the indicator function. A higher $C_a^{\mathrm{rank}}$ indicates greater agreement with the checkpoint ordering produced by SFT-then-Eval. Pairs tied under SFT-then-Eval are excluded from $\mathcal{P}_a$.

\subsection{Direct Task Vector Transfer Results}
\label{sec:direct-transfer-results}

\begin{figure}[h]
    \centering
    \includegraphics[width=0.8\textwidth]{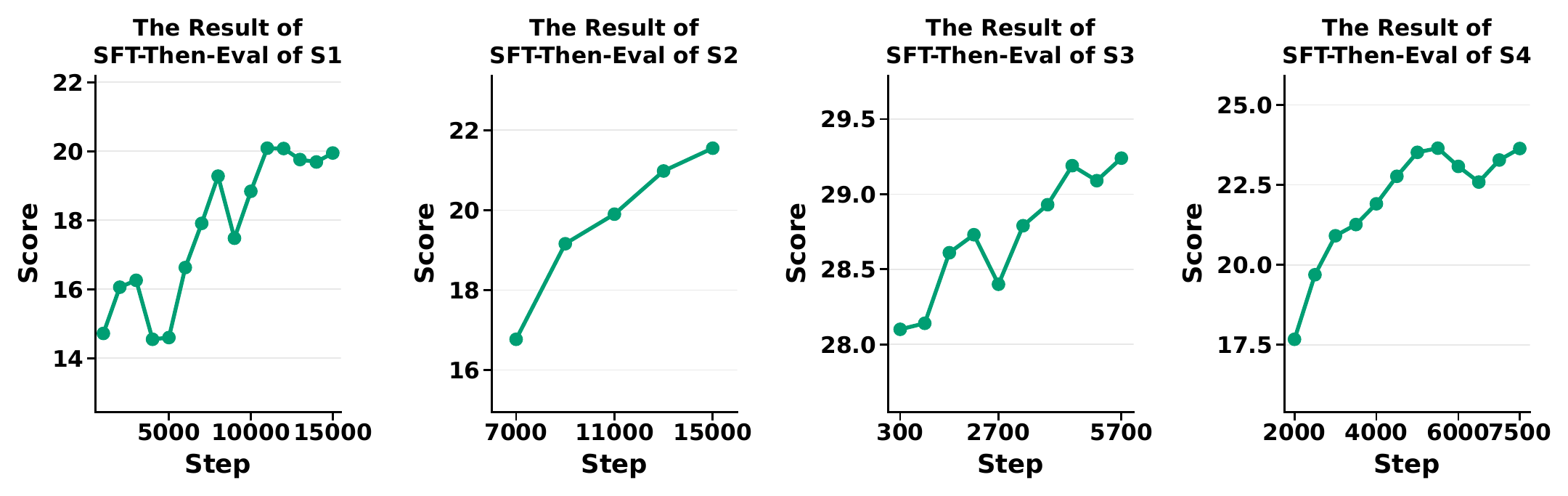}
    \caption{The score of SFT-then-Eval over training steps.}
    \label{fig:sft-then-eval}
\end{figure}

\begin{figure}[h]
    \centering
    \includegraphics[width=0.8\textwidth]{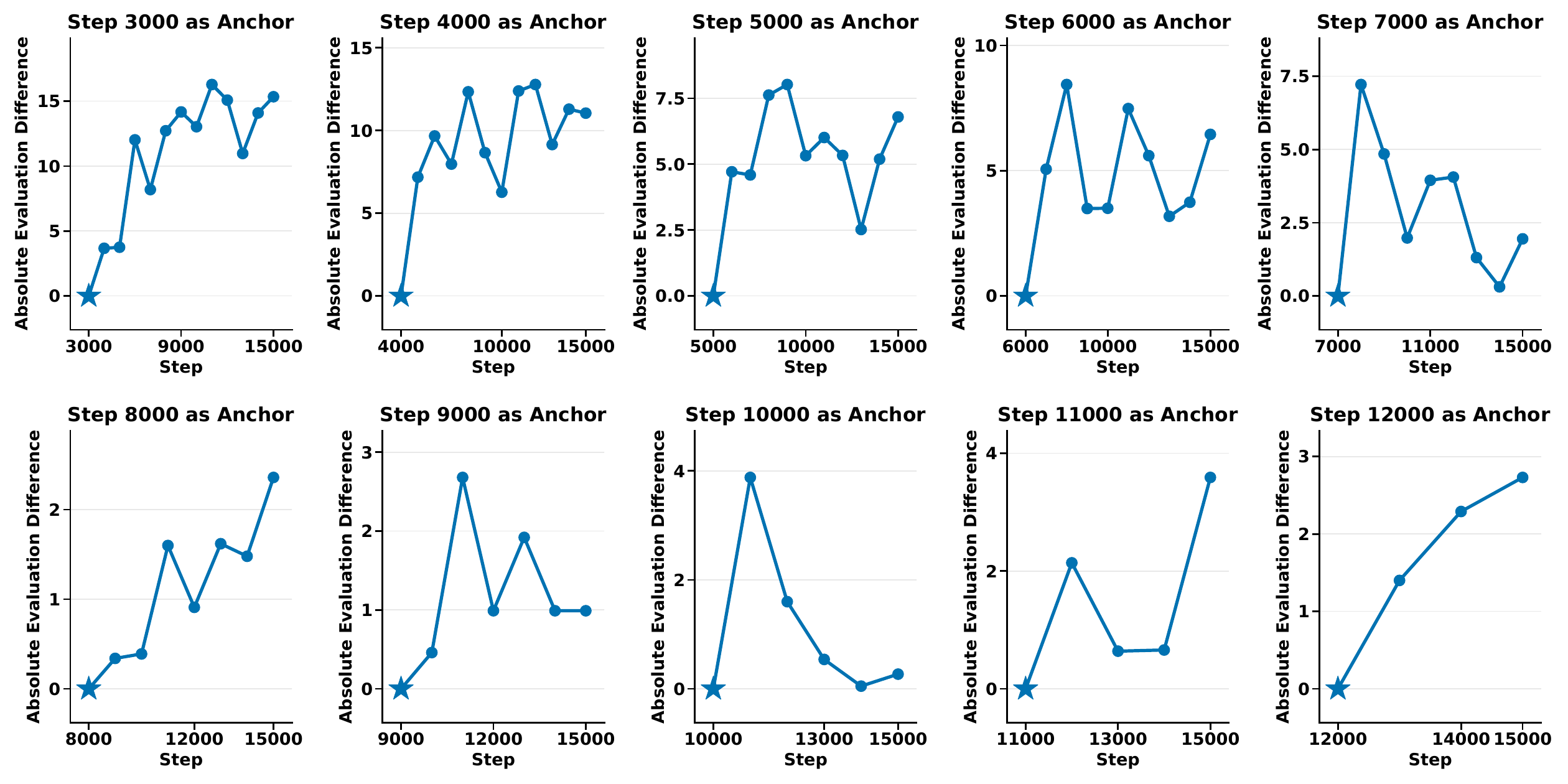}
    \caption{Absolute evaluation difference between direct task vector transfer and SFT-then-Eval across target checkpoints in S1. Each panel corresponds to an anchor step from 3,000 to 12,000. The star marks the anchor step itself, where the difference is zero because the anchor task vector is applied to its own checkpoint.}
    \label{fig:s1-anchor}
\end{figure}

Figure~\ref{fig:sft-then-eval} shows the SFT-then-Eval scores across pre-training checkpoints in S1–S4. 
For each checkpoint, we report an overall weighted score across the benchmarks in the corresponding setting, with the weights and detailed results provided in Appendix~\ref{sec:app-sft-then-eval}.
The score generally increases with pre-training step in all four settings.

Figure~\ref{fig:s1-anchor} shows the absolute evaluation difference in S1, computed using the overall weighted score. Each panel corresponds to a different anchor checkpoint. For most anchors, the difference generally increases as the target moves farther along the pre-training trajectory, with the 10,000 step anchor as an exception. 
Detailed scores for each benchmark are reported in Appendix~\ref{sec:s1-anchors}.

\begin{figure}[h]
    \centering
    \includegraphics[width=0.9\textwidth]{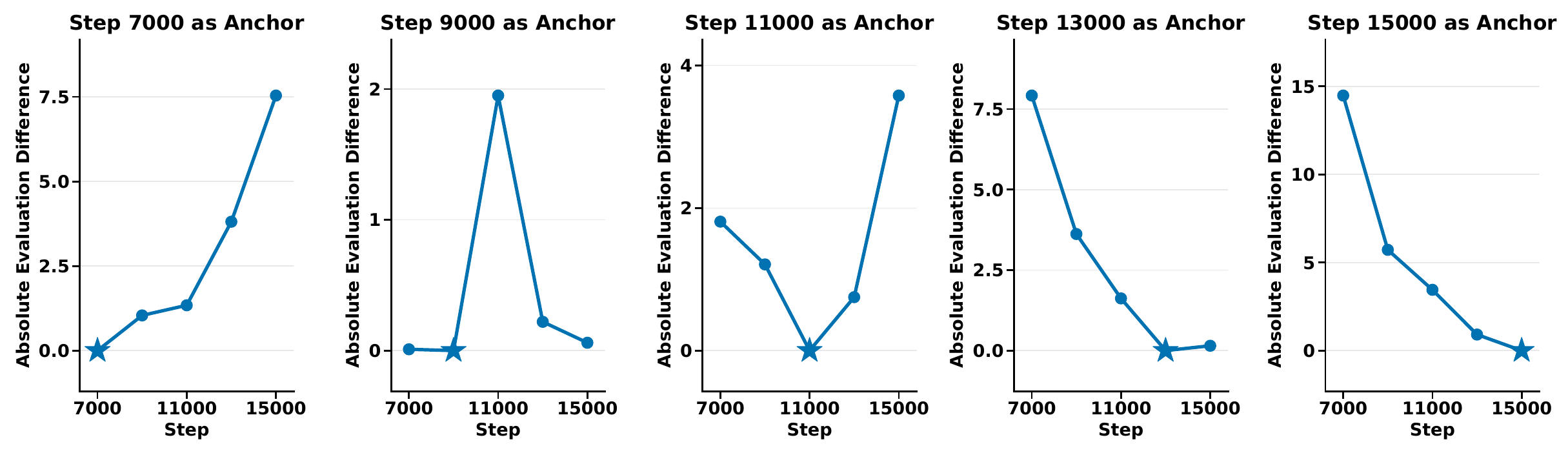}
    \caption{Absolute evaluation difference in S2. Each panel corresponds to an anchor step from 7,000 to 15,000. The star marks the anchor step itself.}
    \label{fig:s2-anchor}
\end{figure}

\begin{figure}[h]
    \centering
    \includegraphics[width=0.8\textwidth]{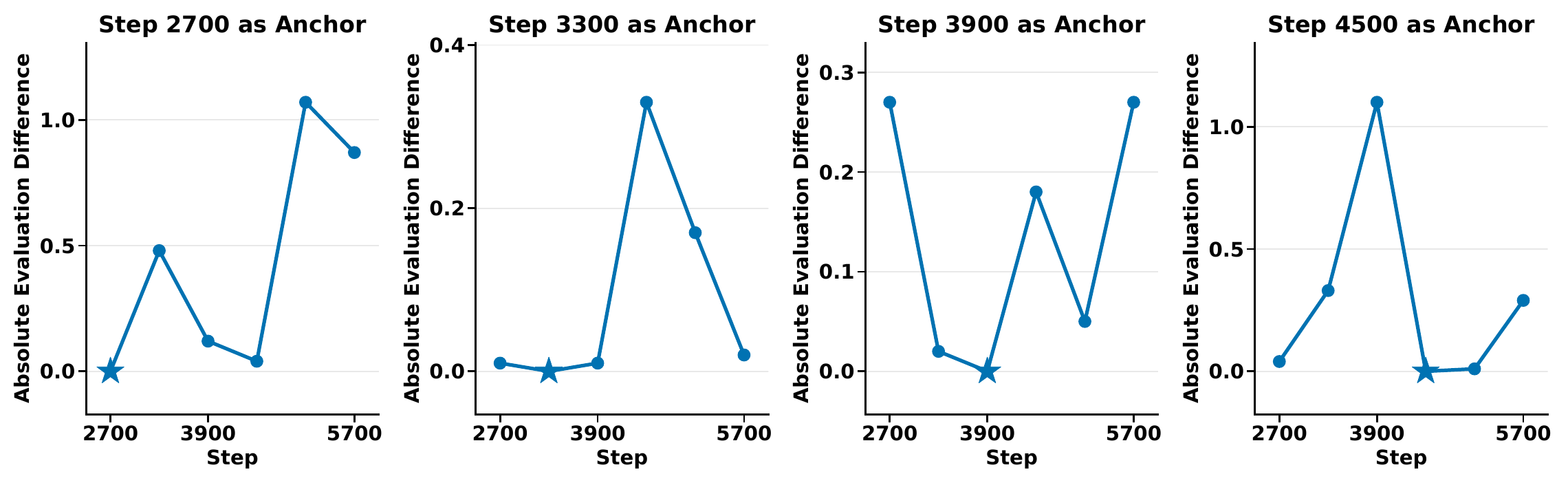}
    \caption{Absolute evaluation difference in S3. Each panel corresponds to an anchor step from 2,700 to 4,500. The star marks the anchor step itself.}
    \label{fig:s3-anchor}
\end{figure}

\begin{figure}[h]
    \centering
    \includegraphics[width=0.9\textwidth]{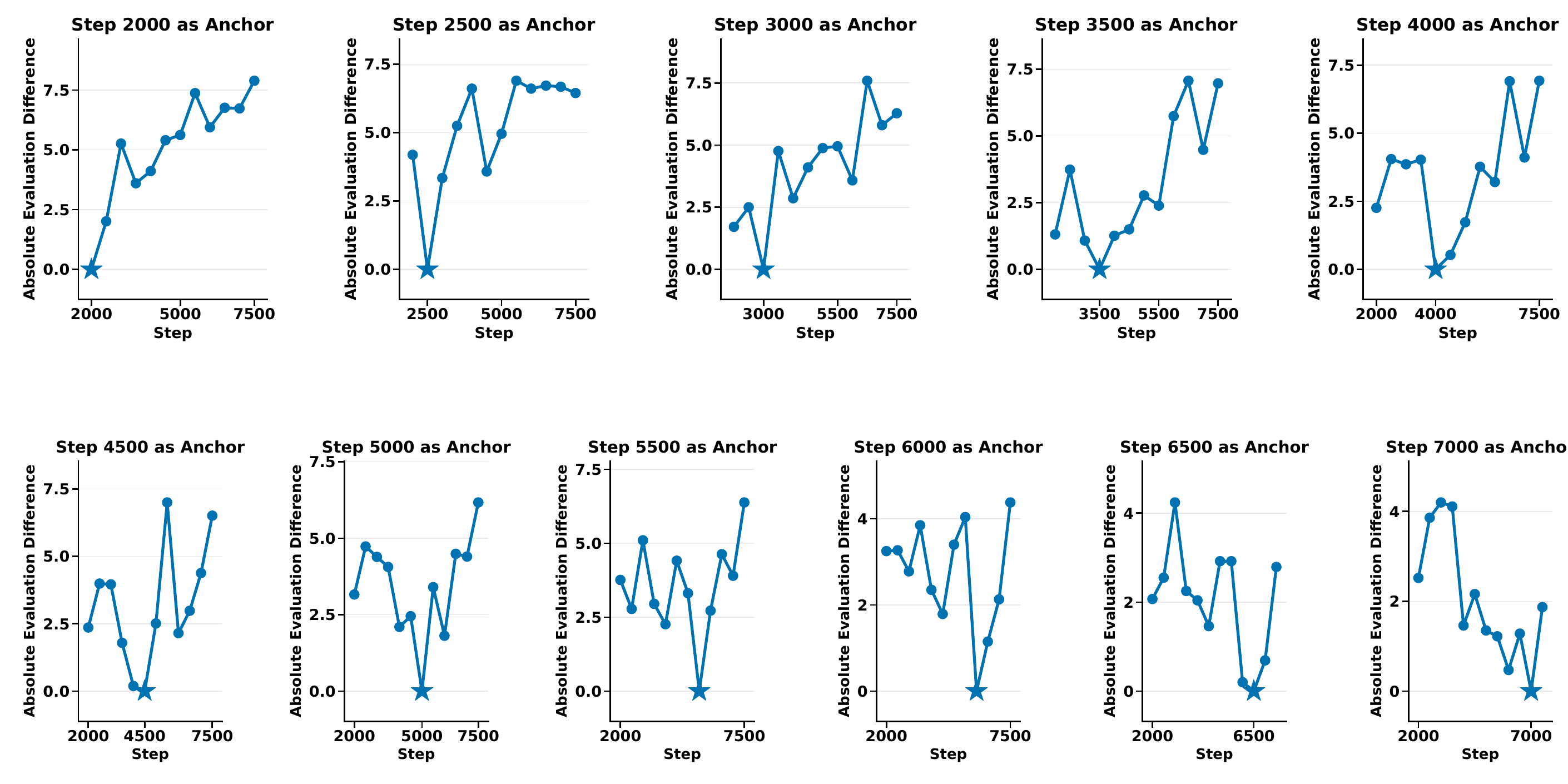}
    \caption{Absolute evaluation difference in S4. Each panel corresponds to an anchor step from 2,000 to 7,000. The star marks the anchor step itself.}
    \label{fig:s4-anchor}
\end{figure}

Figures~\ref{fig:s2-anchor}, \ref{fig:s3-anchor}, and \ref{fig:s4-anchor} present the corresponding results for S2, S3, and S4, which exhibit a similar general pattern: the evaluation difference tends to increase as the target checkpoint moves farther from the anchor. 
To quantify this trend, we compute the Pearson correlation between the absolute evaluation difference and the distance between anchor and target steps for each anchor, then average the correlations within each setting. The mean correlations are positive across all four settings: 0.14 for S1, 0.63 for S2, 0.20 for S3, and 0.58 for S4.
All absolute evaluation differences shown here are computed using the overall score for each setting.

\begin{figure}[h]
    \centering
    \includegraphics[width=\textwidth]{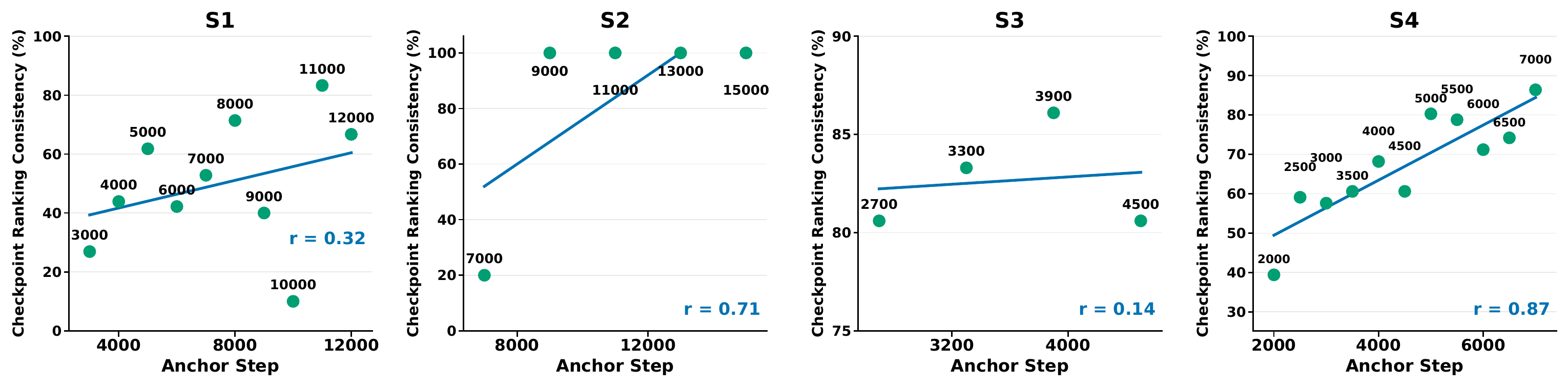}
    \caption{Checkpoint ranking consistency across anchor steps in S1–S4. The anchor step denotes the source checkpoint for task vector transfer. Blue lines show linear fits, and r denotes the Pearson correlation between anchor step and checkpoint ranking consistency.}
    \label{fig:checkpoint-ranking-consistency}
\end{figure}

Figure~\ref{fig:checkpoint-ranking-consistency} shows checkpoint ranking consistency across anchor steps. 
In general, checkpoint ranking consistency increases with the anchor step, suggesting that using later checkpoints as anchors tends to yield more consistent rankings.

In summary, we draw three main conclusions from our experimental results: 
(a) Task vector transfer is effective, enabling pre-training checkpoints to exhibit post-training capabilities. 
Pre-training checkpoints alone are generally unable to perform on benchmarks such as SWE-bench Verified and Multi-SWE-bench Flash, yielding near-zero or unmeasurable scores.
(b) For a fixed anchor checkpoint, the absolute evaluation difference generally increases with the distance between the anchor step and the target step.
(c) Checkpoint ranking consistency generally improves with later anchor steps.

\subsection{Weight Space Analysis}
\label{sec:weight-analysis}

Task vector transfer can be viewed as using the task vector from an anchor checkpoint to approximate the parameter update that SFT would produce at a target checkpoint where SFT has not been run. 
To understand this approximation, we analyze pre-training updates and task vectors across checkpoints.

Let $s_i$ and $s_{i+1}$ denote the steps of two consecutive pre-training checkpoints. We define the \textbf{pre-training weight update} between them as
\begin{equation}
\Delta \theta_i^{\mathrm{base}}
=
\theta_{s_{i+1}}^{\mathrm{base}}
-
\theta_{s_i}^{\mathrm{base}}.
\end{equation}
We measure its cosine similarity with the task vector at step $s_i$:
\begin{equation}
c_i^{\mathrm{TV,base}}
=
\frac{
\left\langle \tau_{s_i}, \Delta \theta_i^{\mathrm{base}} \right\rangle
}{
\left\|\tau_{s_i}\right\|_2
\left\|\Delta \theta_i^{\mathrm{base}}\right\|_2
}.
\end{equation}

\begin{figure}[h]
    \centering
    \includegraphics[width=\textwidth]{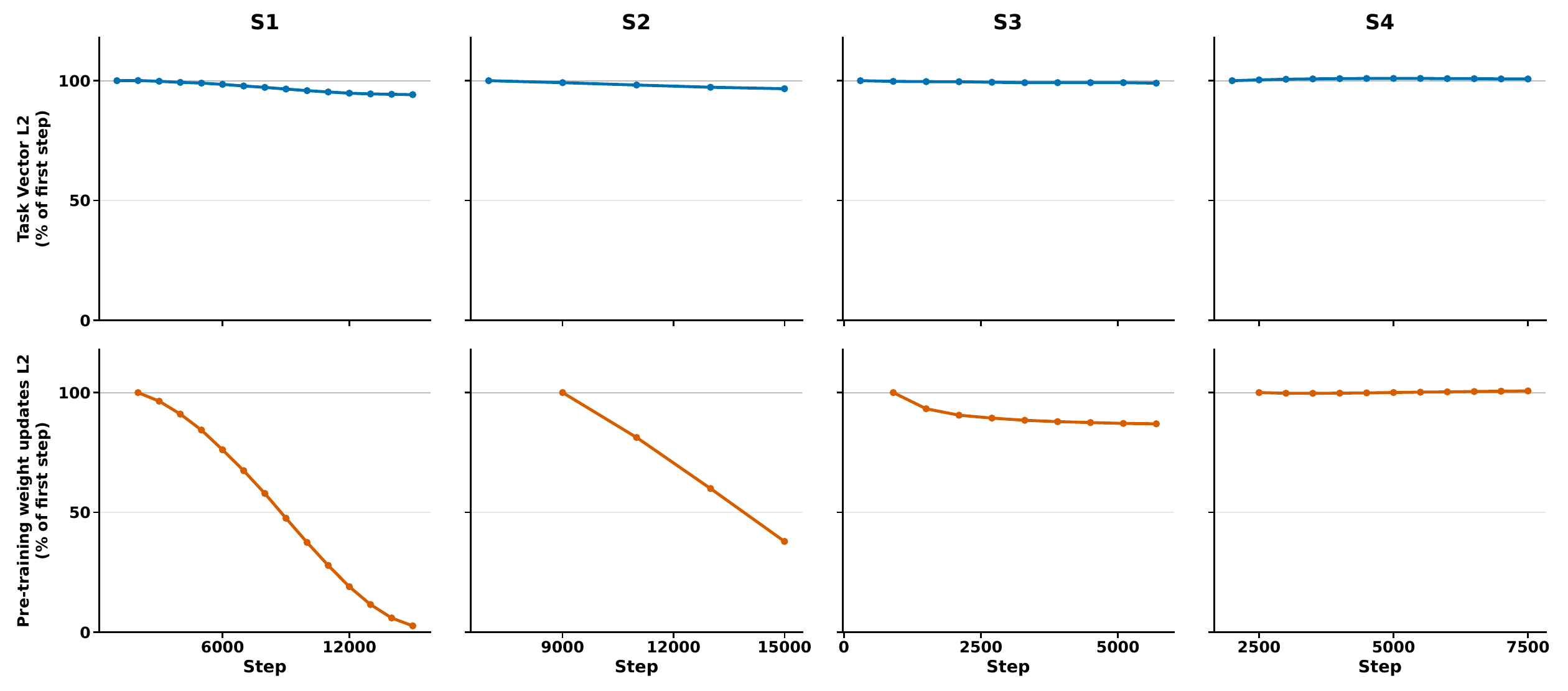}
    \caption{Normalized L2 norms of task vectors (top) and pre-training weight updates (bottom) across pre-training steps in S1--S4. Each curve is normalized to its value at the first step, which is set to 100\%.}
    \label{fig:weight-l2}
\end{figure}

We first compare the magnitudes of task vectors and pre-training weight updates across checkpoints using their L2 norms, as shown in Figure~\ref{fig:weight-l2}.
We observe two patterns. First, the task vector L2 norm remains relatively stable across checkpoints in all four settings. Second, the pre-training weight update L2 norm decreases over training in S1, S2, and S3, which use decayed learning rate schedules. 
In S4, which uses a constant learning rate, the pre-training weight update L2 norm remains relatively stable. 
The per-checkpoint norm values are reported in Appendix~\ref{app:weight-norms}.

We also examine the norm and pairwise cosine similarity of task vectors. For two checkpoints at steps $s_i$ and $s_j$, we define their task vector cosine similarity as
\begin{equation}
c_{ij}^{\mathrm{TV}}
=
\frac{
\left\langle \tau_{s_i}, \tau_{s_j} \right\rangle
}{
\left\|\tau_{s_i}\right\|_2
\left\|\tau_{s_j}\right\|_2
}.
\end{equation}

\begin{figure}[b]
    \centering
    \includegraphics[width=\textwidth]{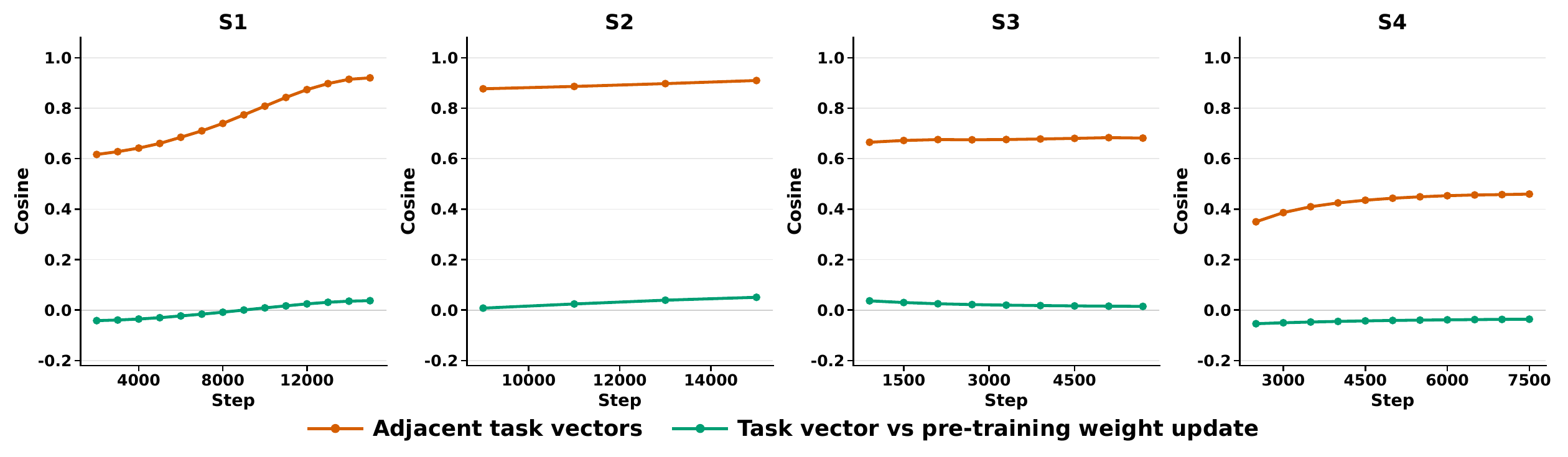}
    \caption{Cosine similarities across pre-training steps in S1--S4. Orange curves show $c_{i,i+1}^{\mathrm{TV}}$, the cosine similarity between task vectors at consecutive checkpoints. Green curves show $c_i^{\mathrm{TV,base}}$, the cosine similarity between the task vector at step $s_i$ and the corresponding pre-training weight update.}
    \label{fig:weight-cosine}
\end{figure}

Figure~\ref{fig:weight-cosine} compares the cosine similarity between adjacent task vectors and that between each task vector and its corresponding pre-training weight update.
Adjacent task vectors have positive cosine similarity in all four settings. This similarity increases over training in S1 and S4. In contrast, the cosine similarity between task vectors and pre-training weight updates stays close to zero across all four settings, indicating that these update directions are nearly orthogonal. Since adjacent cosine similarity captures only local alignment, we next examine task vector similarity across checkpoint pairs with larger separations.

\begin{figure}[t]
    \centering
    \includegraphics[width=\textwidth]{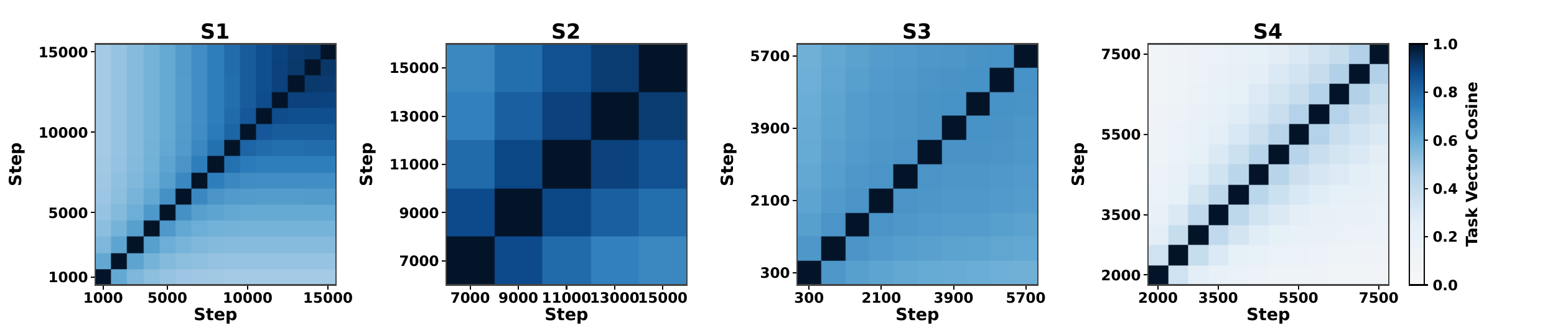}
    \caption{Pairwise cosine similarities between task vectors across pre-training steps in S1--S4. The horizontal and vertical axes indicate checkpoint steps, and each cell shows $c_{ij}^{\mathrm{TV}}$. Darker cells indicate higher cosine similarity.}
    \label{fig:task-vector-heatmap}
\end{figure}

Figure~\ref{fig:task-vector-heatmap} visualizes the pairwise cosine similarities between task vectors across checkpoint pairs in S1--S4.
The heatmaps reveal two patterns. First, task vector cosine similarity generally decreases as the distance between checkpoint steps increases, as shown by lower similarity values farther from the diagonal. Second, task vectors from later portions of the pre-training trajectories tend to have higher overall pairwise cosine similarity. 
To quantify the first pattern, we regress pairwise cosine similarity on the absolute distance between checkpoint steps, using all off-diagonal pairs. The fitted slopes are negative in all four settings, ranging from $-0.0713$ to $-0.0166$ per 1,000 pre-training steps. The Spearman correlations are also negative in every setting, ranging from $-0.925$ to $-0.629$. These results show that task vectors become less similar as their checkpoint separation increases.
We next compute, for each checkpoint, the mean cosine similarity with task vectors at checkpoints within two positions in the sequence, excluding the checkpoint itself. This local mean cosine shows a positive trend with pre-training step in all four settings, with Pearson correlations ranging from $0.940$ to $0.989$. From the first to the last checkpoint, it increases from $0.589$ to $0.916$ in S1, from $0.834$ to $0.883$ in S2, from $0.655$ to $0.680$ in S3, and from $0.304$ to $0.422$ in S4. Together, these results show that task vector similarity decreases with checkpoint separation, while task vectors from later checkpoints tend to be more similar to their local neighbors.
We provide additional analyses of task vector changes across checkpoints and layer-wise weight patterns in the Appendix~\ref{sec:app-weight-analysis}.

These weight space patterns are consistent with the evaluation results. 
First, task vectors exhibit consistent patterns across the four pre-training settings. Their L2 norms remain relatively stable, while their cosine similarity to nearby task vectors is high and tends to increase at later pre-training steps. 
This indicates that task vectors at nearby checkpoints are similar in both scale and direction. 
In addition, task vectors are nearly orthogonal to pre-training weight updates, suggesting that SFT updates and pre-training updates lie along largely distinct directions in parameter space. Together, these patterns provide a weight space perspective on the effectiveness of task vector transfer: a task vector remains similar across nearby checkpoints, while pointing in a direction distinct from the ongoing pre-training weight update.
Second, since task vector norms remain relatively stable across checkpoints, we focus on changes in their directions. We find that the cosine similarity between task vectors decreases as the distance between their corresponding checkpoints increases. 
To quantify this relationship, we compute the Pearson and Spearman correlations between task vector cosine similarity and absolute evaluation difference across anchor–target pairs within each setting, then average the correlations over S1–S4. The mean Pearson and Spearman correlations are -0.589 and -0.525, respectively, indicating that higher task vector similarity is generally associated with a smaller evaluation difference.
Third, the task vector heatmaps show that task vectors from later checkpoints are more similar to nearby task vectors, consistent with the higher checkpoint ranking consistency observed for later anchors.
To quantify this pattern, we compute the Pearson and Spearman correlations between each anchor's local mean task vector cosine similarity and checkpoint ranking consistency within each setting, then average the correlations over S1–S4. The mean Pearson and Spearman correlations are 0.530 and 0.642, respectively, indicating that higher local task vector similarity is generally associated with greater checkpoint ranking consistency.

To interpret this association, we consider the strong hypothesis that models that are closer in parameter space tend to have more similar benchmark performance. 
Our findings are also conceptually related to Neural Thickets, which argues that task specific experts become dense in the neighborhood of large, well pretrained models \citep{gan2026neural}. From this perspective, a transferred task vector may provide useful post training capabilities without exactly matching the target checkpoint's SFT update. However, this does not mean that the update direction is unimportant: our results show that directional mismatch remains associated with the difference from SFT-then-Eval.

\subsection{Logit Space Analysis}
\label{sec:logit-space-analysis}

The weight space analysis characterizes task vector geometry and how it changes across checkpoints. 
A complementary logit space analysis compares the next token distributions of models obtained through task vector transfer on identical prefixes from a fixed set of SWE traces.

To compare next token predictions, we measure top-200 overlap, Jensen--Shannon (JS) divergence, and top-1 mismatch.
Top-200 overlap is the fraction of one model's top 200 candidate tokens that also appear in the other model's list. 
We compute JS divergence between their next token distributions after renormalizing each over their shared top-200 candidates~\citep{lin1991divergence}. Top-1 mismatch measures how often the models predict different top-ranked tokens.
Greater agreement is indicated by a higher top-200 overlap, a lower JS divergence, and a lower top-1 mismatch.
We average each metric over token positions within a trajectory, then weight trajectories equally.

\begin{figure}[h]
    \centering
    \includegraphics[width=\linewidth]{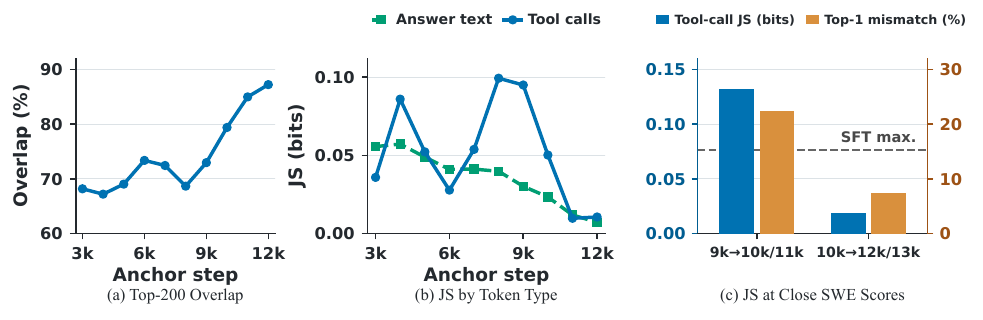}
    \caption{Logit space analysis in S1. (a) Mean top-200 overlap by anchor.
    (b) Mean JS divergence by anchor for answer text and tool calls.
    (c) Tool call JS divergence and top-1 mismatch for two pairs with similar
    SWE-bench Verified score gaps. The dashed line in (c) marks the maximum tool call JS divergence
    between adjacent SFT-then-Eval checkpoints.}
    \label{fig:tape-logits-overview}
\end{figure}

Figure~\ref{fig:tape-logits-overview}(a) shows that mean top-200 overlap is generally higher at later anchors.
Figure~\ref{fig:tape-logits-overview}(b) shows that answer text JS generally decreases across anchors.
Tool call JS fluctuates across early and middle anchors but declines later.
Despite similarly small SWE-bench Verified score gaps, the two transfer pairs in Figure~\ref{fig:tape-logits-overview}(c)
differ markedly in tool call JS divergence and top-1 mismatch. The first pair exceeds the maximum
tool call JS divergence observed between adjacent SFT-then-Eval checkpoints, while the second falls
substantially below it. 
Overall, agreement in logit space is generally higher at later anchors.
Similar SWE-bench Verified scores do not necessarily imply such agreement.
Details are provided in Appendix~\ref{sec:app-logits}.

\section{PCA-Guided Task Vector Correction}
\label{sec:pca-guided-correction}

The weight space analysis shows that task vector norms vary relatively little across checkpoints, while task vector changes exhibit limited directional persistence. Motivated by these observations, we compare methods that use the latest task vector information or historical averages. We further examine whether projecting task vector changes onto the leading principal component (PC1) provides a more accurate correction.

\subsection{Method}
\label{sec:pca-correction-method}

\begin{figure*}[h]
    \centering
    \includegraphics[width=0.85\textwidth]{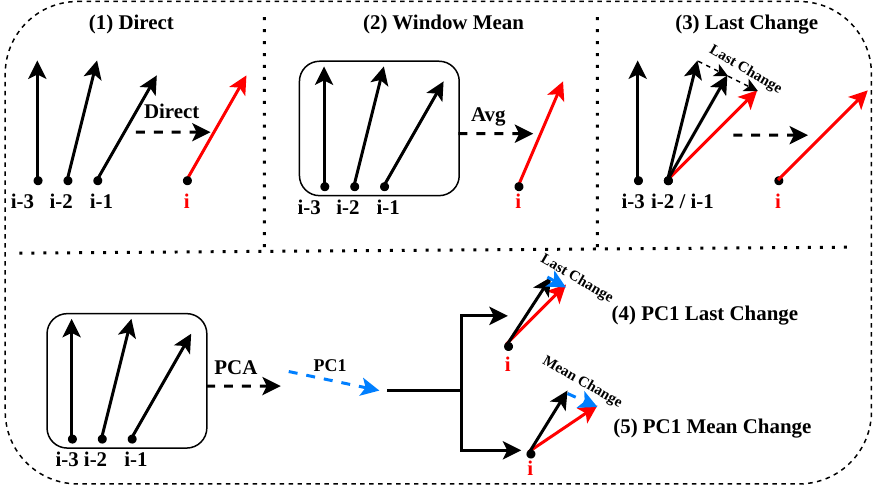}
    \caption{Overview of the five task vector transfer methods. Direct transfers the anchor task vector, Window Mean averages historical task vectors, and Last Change extrapolates the latest task vector change. PC1 Last Change and PC1 Mean Change project the latest and average historical changes, respectively, onto PC1 before correcting the anchor task vector.}
    \label{fig:pca-correction-overview}
\end{figure*}

Let $a$ denote the latest checkpoint with an available SFT result, and let $t>a$ denote a target checkpoint. Each method uses only task vectors observed up to the anchor, $\{\tau_1,\ldots,\tau_a\}$, to construct an estimate $\widehat{\tau}_{t\mid a}$. Figure~\ref{fig:pca-correction-overview} provides an overview of the five methods. For brevity, we refer to them below by the short names shown in the figure: Direct, Window Mean, Last Change, PC1 Last Change, and PC1 Mean Change.

For method $m$, the estimated target model is
\begin{equation}
\widehat{\theta}_{t\mid a}^{\mathrm{SFT},m}
=
\theta_t^{\mathrm{base}}
+
\widehat{\tau}_{t\mid a}^{m}.
\end{equation}

\textbf{Direct Task Vector Transfer (Direct).}
This method directly transfers the latest available task vector:
\begin{equation}
\widehat{\tau}_{t\mid a}^{\mathrm{Direct}}
=
\tau_a.
\end{equation}

\textbf{Window Mean Task Vector Transfer (Window Mean).}
This method averages the most recent $w$ task vectors:
\begin{equation}
\widehat{\tau}_{t\mid a}^{\mathrm{WindowMean}}
=
\frac{1}{w}
\sum_{i=a-w+1}^{a}\tau_i,
\end{equation}
where $w\leq a$ is the window size.

\textbf{Last Change Extrapolation Task Vector Transfer (Last Change).}
We define the latest task vector change as
\begin{equation}
\Delta\tau_a
=
\tau_a-\tau_{a-1}.
\end{equation}
This method adds the latest change to the anchor task vector:
\begin{equation}
\widehat{\tau}_{t\mid a}^{\mathrm{LastChange}}
=
\tau_a+\Delta\tau_a.
\end{equation}

\textbf{PC1 Guided Last Change Task Vector Transfer (PC1 Last Change).}
We compute PC1 from the centered historical task vectors available at the anchor:
\begin{equation}
\mu_a
=
\frac{1}{a}\sum_{i=1}^{a}\tau_i,
\qquad
p_1
=
\arg\max_{\lVert p\rVert_2=1}
\sum_{i=1}^{a}
\left[p^\top(\tau_i-\mu_a)\right]^2.
\end{equation}
The projection matrix onto PC1 is
\begin{equation}
\Pi_1=p_1p_1^\top.
\end{equation}
We project the latest task vector change onto PC1 and add it to the anchor task vector:
\begin{equation}
\widehat{\tau}_{t\mid a}^{\mathrm{PC1LastChange}}
=
\tau_a+\Pi_1\Delta\tau_a.
\end{equation}

\textbf{PC1 Guided Mean Change Task Vector Transfer (PC1 Mean Change).}
Rather than using only the latest change, this method averages the historical task vector changes:
\begin{equation}
\overline{\Delta\tau}_a
=
\frac{1}{a-1}\sum_{i=2}^{a}\Delta\tau_i,
\qquad
\Delta\tau_i=\tau_i-\tau_{i-1}.
\end{equation}
It projects the average change onto PC1 and adds the projected change to the anchor task vector:
\begin{equation}
\widehat{\tau}_{t\mid a}^{\mathrm{PC1MeanChange}}
=
\tau_a+\Pi_1\overline{\Delta\tau}_a.
\end{equation}

The five methods compare the use of recent information, represented by the latest anchor task vector or task vector change, with historical information, represented by averages over a window of past task vectors or changes. 
Appendix~\ref{sec:app-weight-analysis} shows that task vector changes have limited directional persistence, suggesting substantial noise in their evolution. Motivated by this observation, we investigate PCA as a potential denoising step and introduce two PC1 guided variants, which project the latest or mean historical task vector change onto PC1.

\subsection{Experimental Setup and Evaluation}
\label{sec:pca-correction-experiments}

We evaluate the five methods on S1 and S4, which contain the most checkpoints and are representative of the four settings. 
For each anchor \(a\), the methods use only historical task vectors \(\{\tau_1,\ldots,\tau_a\}\) to predict task vectors for targets \(t>a\). The target checkpoint’s SFT result is used only as the evaluation reference.

For method $m$, we compute the absolute evaluation difference as
\begin{equation}
D_{a,t}^{\mathrm{eval},m}
=
\left|
\mathcal{M}\!\left(
\widehat{\theta}_{t\mid a}^{\mathrm{SFT},m}
\right)
-
\mathcal{M}\!\left(
\theta_t^{\mathrm{SFT}}
\right)
\right|,
\end{equation}
where $\mathcal{M}$ denotes the benchmark metric. A smaller value indicates that method $m$ more closely matches SFT-then-Eval. 
For S1, we use anchors at steps 10,000, 11,000, and 12,000, and evaluate each method on the next three target checkpoints. For S4, we use anchors at steps 4,500, 5,000, 5,500, and 6,000, and likewise evaluate each method on the next three target checkpoints. The main table reports the absolute evaluation differences averaged across the selected anchors and their corresponding target checkpoints within each setting.

\begin{table*}[h]
\centering
\small
\setlength{\tabcolsep}{3pt}
\resizebox{\textwidth}{!}{%
\begin{tabular}{lccc|ccccccc}
\hline
\multirow[c]{3}{*}{Method}
& \multicolumn{3}{c|}{S1}
& \multicolumn{7}{c}{S4} \\
\cline{2-4} \cline{5-11}
& \multirow[c]{2}{*}{Overall}
& \multirow[c]{2}{*}{SWE-Bench}
& \multirow[c]{2}{*}{Multi-SWE}
& \multirow[c]{2}{*}{Overall}
& \multirow[c]{2}{*}{\shortstack[c]{General\\Knowledge}}
& \multirow[c]{2}{*}{Factuality}
& \multirow[c]{2}{*}{Multilingual}
& \multirow[c]{2}{*}{\shortstack[c]{Instruction\\Following}}
& \multirow[c]{2}{*}{Reasoning}
& \multirow[c]{2}{*}{Code} \\
& & & & & & & & & & \\
\hline
\textbf{Direct}
& 1.76 & 2.51 & 1.45
& 3.36 & 5.39 & 2.75 & 5.65 & 4.52 & \textbf{1.22} & 5.06 \\
\textbf{Window Mean}
& 4.09 & 5.45 & 2.87
& 2.67 & \textbf{4.82} & 2.28 & \textbf{4.25} & 4.40 & 1.86 & 4.08 \\
\textbf{Last Change}
& 8.61 & 12.61 & 4.60
& 4.58 & 7.46 & 3.55 & 5.67 & 4.67 & 1.50 & 7.83 \\
\textbf{PC1 Last Change}
& \textbf{1.64} & \textbf{2.47} & \textbf{1.38}
& \textbf{2.48} & \textbf{4.82} & 2.71 & 4.27 & \textbf{3.69} & 1.41 & \textbf{3.46} \\
\textbf{PC1 Mean Change}
& 3.49 & 4.70 & 2.28
& 3.14 & 5.86 & \textbf{2.24} & 4.37 & 4.55 & 1.63 & 4.89 \\
\hline
\end{tabular}%
}
\caption{Absolute evaluation differences for the five methods in S1 and S4. Lower values indicate closer agreement with SFT-then-Eval.}
\label{tab:s1-s4-correction-results}
\end{table*}

\subsection{Results}
\label{sec:pca-correction-results}

\begin{figure*}[h]
    \centering
    \includegraphics[width=0.8\textwidth]{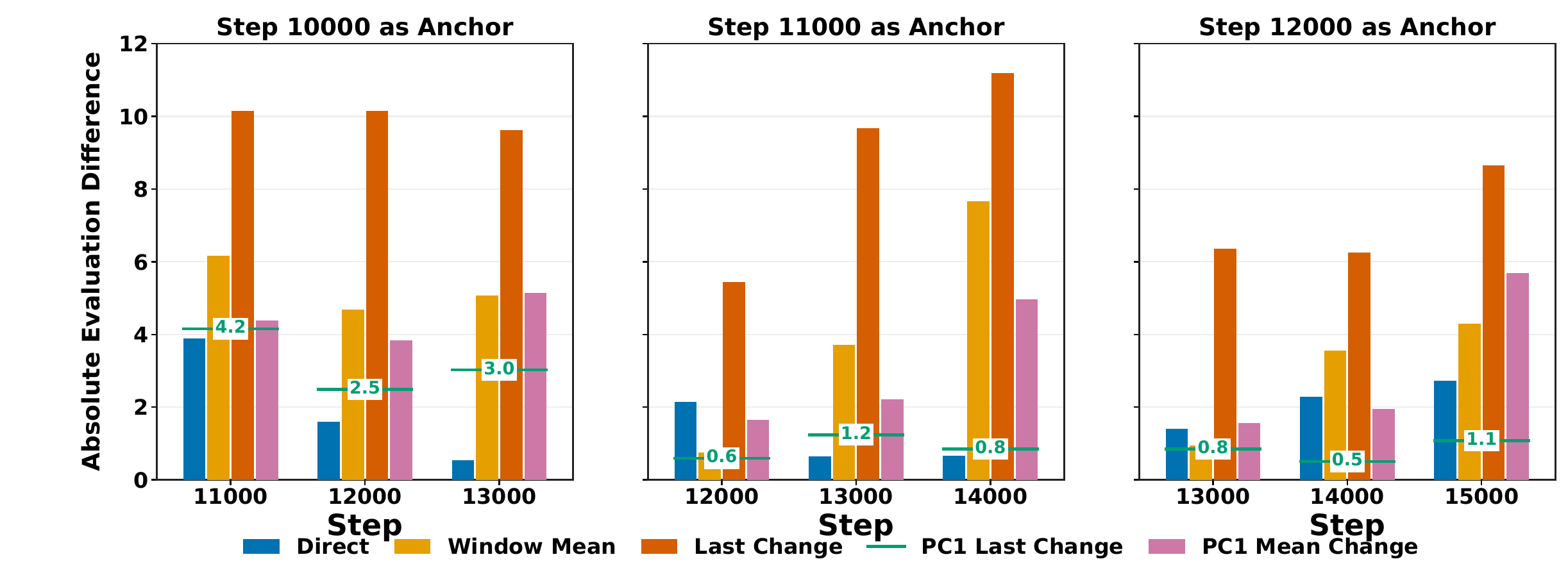}
    \caption{Absolute evaluation differences in the overall score for each target checkpoint in S1. Each panel corresponds to an anchor at step 10,000, 11,000, or 12,000. Lower values indicate closer agreement with SFT-then-Eval.}
    \label{fig:s1-anchor-method-breakdown}
\end{figure*}

\begin{figure*}[h]
    \centering
    \includegraphics[width=\textwidth]{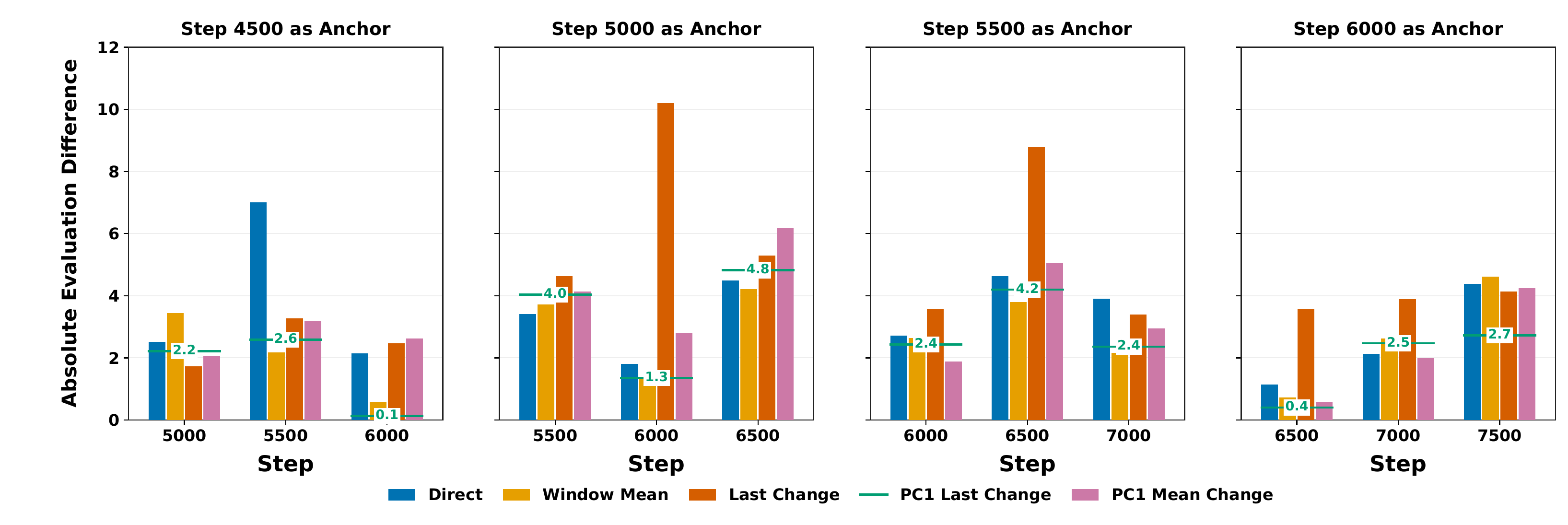}
    \caption{Absolute evaluation differences in the overall score for each target checkpoint in S4. Each panel corresponds to an anchor at step 4,500, 5,000, 5,500, or 6,000. Lower values indicate closer agreement with SFT-then-Eval.}
    \label{fig:s4-anchor-method-breakdown}
\end{figure*}

Table~\ref{tab:s1-s4-correction-results} reports the absolute evaluation differences for the five methods in S1 and S4. Lower values indicate closer agreement with SFT-then-Eval.
Figure~\ref{fig:s1-anchor-method-breakdown} and Figure~\ref{fig:s4-anchor-method-breakdown} show the absolute evaluation differences for individual target checkpoints under each anchor.
In S1, PC1 Last Change achieves the lowest absolute evaluation difference overall and on both SWE-Bench and Multi-SWE. Direct ranks second across all three metrics, while Last Change has the largest differences. In S4, PC1 Last Change achieves the lowest overall difference and the best results on instruction following and code. Window Mean performs best on General, and Direct performs best on reasoning.

Overall, PC1 Last Change performs best, reducing the overall absolute evaluation difference relative to Direct by 0.12 in S1 and 0.88 in S4. PC1 Mean Change performs worse than PC1 Last Change in both settings, suggesting that projecting the mean historical change onto PC1 does not improve the prediction in these experiments. Last Change has the largest overall difference in both settings, indicating that directly extrapolating the latest task vector change is unreliable.

\section{Accelerating SFT with Task Vector Initialization}
\label{sec:continue-sft}

Direct task vector transfer provides an initialization for a target checkpoint without running SFT on that checkpoint. This initialization can have a smaller benchmark score gap to SFT-then-Eval than the target pre-training checkpoint itself. This motivates us to test whether continuing SFT from a task vector initialized checkpoint can approach the SFT-then-Eval score with less target specific training, and whether it improves checkpoint ranking consistency.

\subsection{Cold and Warm Start Formulation}
\label{sec:continue-sft-formulation}

Let $a$ denote an anchor step with an available task vector $\tau_a$, and let $t>a$ denote a target step. We compare two initializations for SFT on the target checkpoint. Cold Start begins from the target pre-training checkpoint, while Warm Start first applies the anchor task vector:
\begin{equation}
\begin{aligned}
\theta_t^{\mathrm{Cold}}(0)
&=
\theta_t^{\mathrm{base}},\\
\theta_{t\mid a}^{\mathrm{Warm}}(0)
&=
\theta_t^{\mathrm{base}}+\tau_a.
\end{aligned}
\end{equation}
Both models are then trained using the same SFT recipe. Let $k$ denote the number of SFT training steps after initialization. We compare the benchmark scores of $\theta_t^{\mathrm{Cold}}(k)$ and $\theta_{t\mid a}^{\mathrm{Warm}}(k)$ with the SFT-then-Eval score $\mathcal{M}(\theta_t^{\mathrm{SFT}})$.

We define the score difference from SFT-then-Eval at training step $k$ as
\begin{equation}
G_{t\mid a}(k)
=
\mathcal{M}\!\left(\theta_{t\mid a}^{\mathrm{Warm}}(k)\right)
-
\mathcal{M}\!\left(\theta_t^{\mathrm{SFT}}\right).
\end{equation}
A value of zero indicates that Warm Start matches the SFT-then-Eval score, while a positive value indicates that it exceeds that score.

\subsection{Experimental Setup}
\label{sec:continue-sft-setup}

\begin{figure*}[b]
    \centering
    \includegraphics[width=\textwidth]{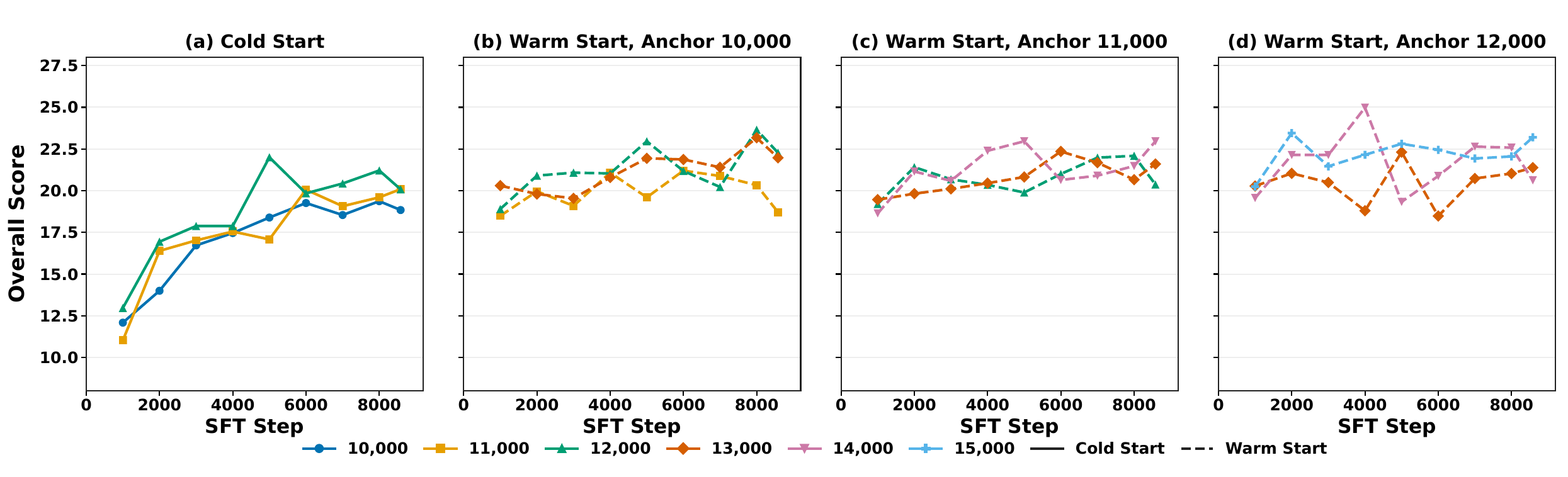}
    \caption{Overall scores during SFT in S1. Panel (a) shows Cold Start runs from the target pre-training checkpoints. Panels (b)--(d) show Warm Start runs using task vectors from anchors at steps 10,000, 11,000, and 12,000, respectively.}
    \label{fig:continue-sft-curves}
\end{figure*}

We evaluate Warm Start in S1 using anchors at steps 10,000, 11,000, and 12,000. For each anchor, we apply its task vector to each of the next three target checkpoints. Cold Start and Warm Start use the same SFT recipe, batch size, data order, and learning rate schedule. The SFT-then-Eval result for each target checkpoint serves as the score reference.
We treat the first Warm Start checkpoint whose score matches or exceeds the target's SFT-then-Eval score as reaching the reference. For each anchor and target pair, let $k^*_{t\mid a}$ denote the first such SFT step:
\begin{equation}
k^*_{t\mid a}
=
\min\left\{
k\in\mathcal{K}_{\mathrm{eval}}
\;\middle|\;
\mathcal{M}\!\left(\theta_{t\mid a}^{\mathrm{Warm}}(k)\right)
\geq
\mathcal{M}\!\left(\theta_t^{\mathrm{SFT}}\right)
\right\},
\end{equation}
where \(\mathcal{K}_{\mathrm{eval}}\) is the set of evaluated SFT steps \(k>0\), excluding initialization at \(k=0\). We define the relative SFT cost as
\begin{equation}
R_{t\mid a}^{\mathrm{SFT}}
=
\frac{k^*_{t\mid a}}{K_{\mathrm{full}}},
\end{equation}
where $K_{\mathrm{full}}$ is the full SFT step budget. This measure counts training after task vector initialization and excludes the cost of producing the anchor task vector.

\subsection{Results}
\label{sec:continue-sft-results}

Figure~\ref{fig:continue-sft-curves} shows the overall scores during SFT in S1. Cold Start scores increase substantially with training, particularly in the early steps. 
Warm Start scores also show an overall increase as SFT proceeds.
Across Warm Start runs, the scores show a modest positive trend, with a mean Pearson correlation of $r=0.47$ and an average gain of 0.21 points per 1,000 SFT steps. By comparison, Cold Start scores increase more consistently, with $r=0.85$ and an average gain of approximately 0.86 points per 1,000 steps. 
These results suggest that task vector initialization provides a strong starting point, while additional SFT yields smaller gains. Detailed results are provided in Appendix~\ref{sec:app-warm-cold}.

At the final evaluated SFT step, Warm Start obtains a higher score than the corresponding Cold Start SFT-then-Eval result in eight of the nine anchor-target pairs. The only exception is the transfer from step 10,000 to step 11,000. Across the nine pairs, the Warm Start score is higher by 1.58 points on average.

\begin{table}[h]
\centering
\small
\setlength{\tabcolsep}{6pt}
\begin{tabular}{lrrr}
\hline
Anchor $\rightarrow$ Target
& SFT Steps to Reach SFT-then-Eval
& Relative Cost
& Tokens Saved (B) \\
\hline
10,000 $\rightarrow$ 11,000 & 4,000 & 46.6\% & 2.387 \\
10,000 $\rightarrow$ 12,000 & 2,000 & 23.3\% & 3.429 \\
10,000 $\rightarrow$ 13,000 & 1,000 & 11.7\% & 3.950 \\
11,000 $\rightarrow$ 12,000 & 2,000 & 23.3\% & 3.429 \\
11,000 $\rightarrow$ 13,000 & 2,000 & 23.3\% & 3.429 \\
11,000 $\rightarrow$ 14,000 & 2,000 & 23.3\% & 3.429 \\
12,000 $\rightarrow$ 13,000 & 1,000 & 11.7\% & 3.950 \\
12,000 $\rightarrow$ 14,000 & 2,000 & 23.3\% & 3.429 \\
12,000 $\rightarrow$ 15,000 & 1,000 & 11.7\% & 3.950 \\
\hline
Average & -- & 22.0\% & 3.487 \\
\hline
\end{tabular}
\caption{Additional SFT cost for Warm Start to match or exceed the SFT-then-Eval score of each target checkpoint.}
\label{tab:warm-start-cost}
\end{table}

As shown in Table~\ref{tab:warm-start-cost}, Warm Start requires an average of 22.0\% of the full SFT budget to reach or exceed the SFT-then-Eval score across the nine anchor-target pairs, saving an average of 3.487 billion training tokens compared with a full Cold Start SFT on each target. 
This calculation includes only the additional SFT after applying the task vector and excludes the cost of producing the anchor task vector.

\begin{figure}[h]
    \centering
    \includegraphics[width=0.8\textwidth]{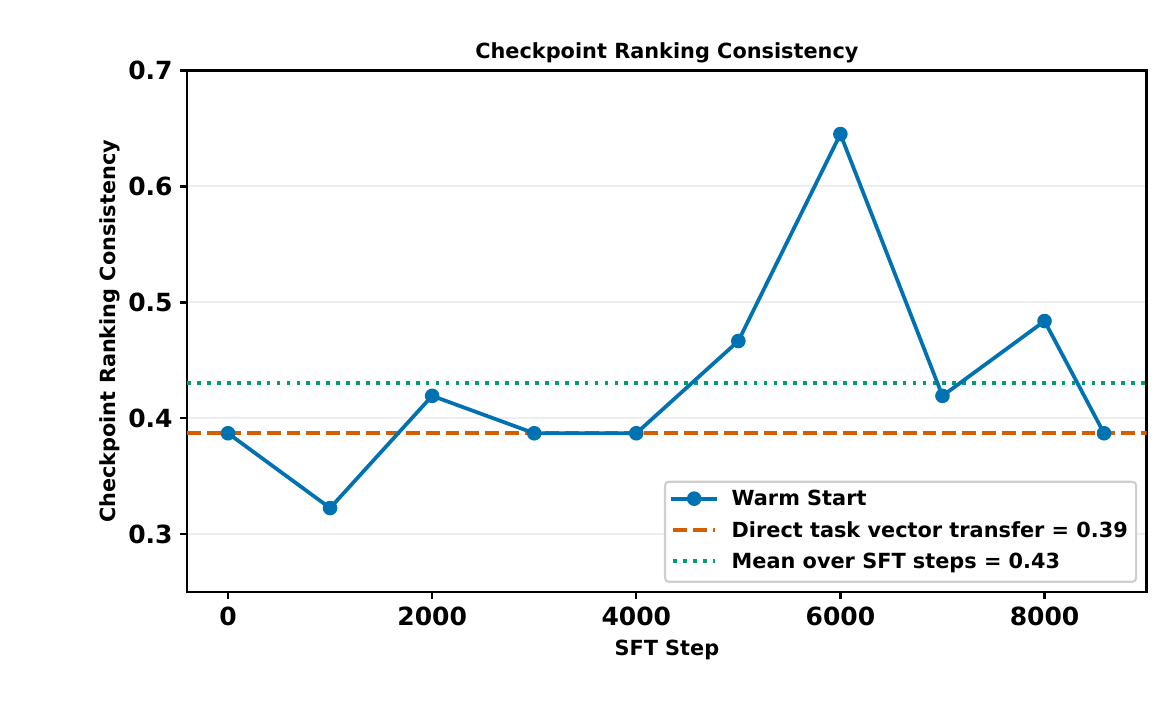}
    \caption{Checkpoint ranking consistency across SFT steps during Warm Start in S1. The orange dashed line marks the direct task vector transfer result (0.39), and the green dotted line marks the mean across evaluated Warm Start SFT steps (0.43).}
    \label{fig:continue-sft-ranking}
\end{figure}

Figure~\ref{fig:continue-sft-ranking} shows checkpoint ranking consistency at each evaluated SFT step during Warm Start. The consistency varies across training steps and peaks at 0.65 after 6,000 steps. Averaged over the evaluated steps, it is 0.43, compared with 0.39 for direct task vector transfer. Thus, Warm Start achieves higher ranking consistency on average.

\begin{figure*}[h]
    \centering
    \includegraphics[width=\textwidth]{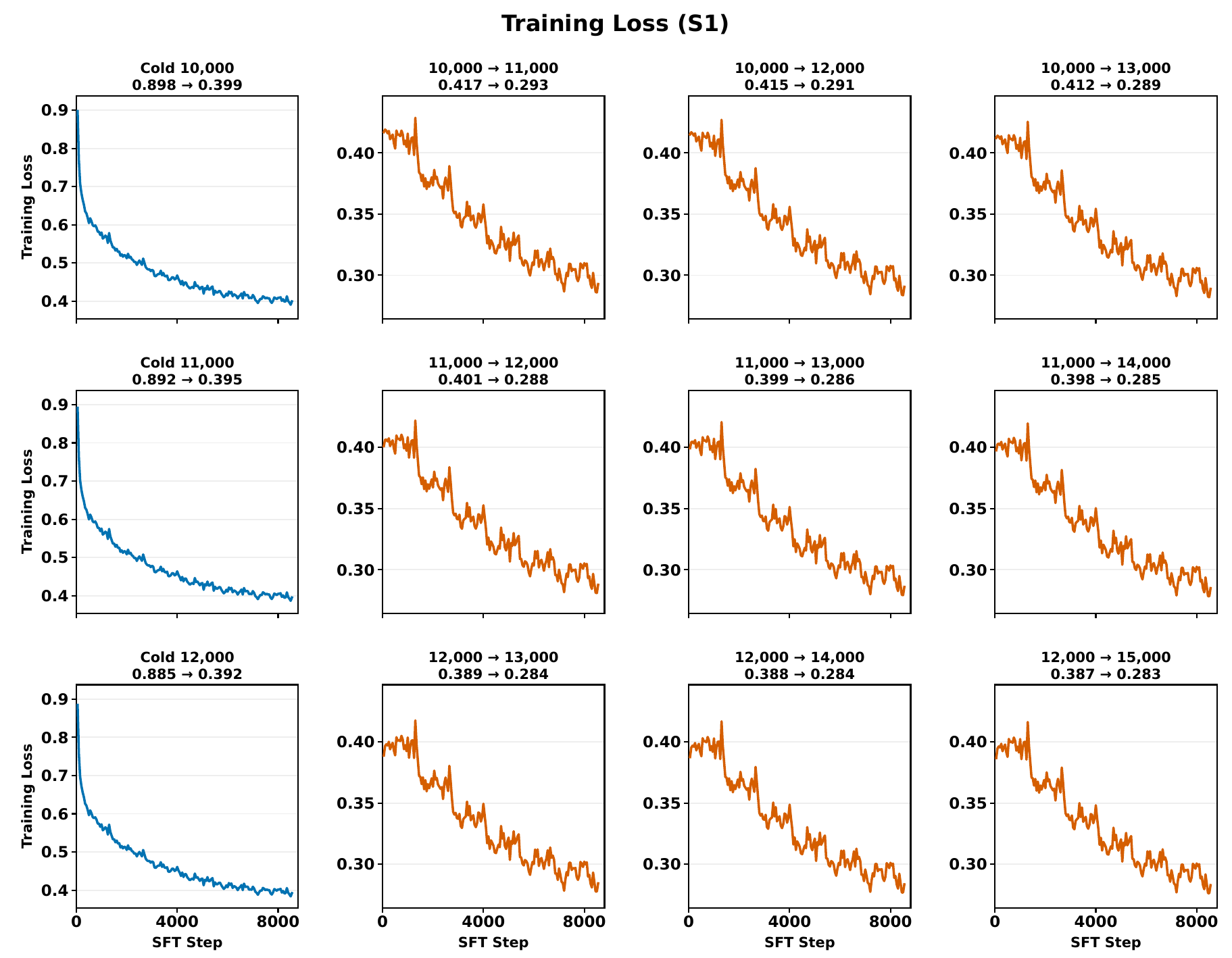}
    \caption{Training loss during SFT in S1. The first column shows Cold Start runs for target checkpoints at steps 10,000, 11,000, and 12,000. The remaining panels show Warm Start runs for each anchor-target pair. Panel titles report the initial and final evaluated training losses.}
    \label{fig:continue-sft-loss}
\end{figure*}

Finally, we compare the training loss trajectories of Cold Start and Warm Start. Figure~\ref{fig:continue-sft-loss} shows that Warm Start begins with a substantially lower training loss than Cold Start across all anchor-target pairs. 
The loss further decreases during SFT, reaching 0.283--0.293 for Warm Start, compared with 0.392--0.399 for Cold Start at the final evaluated step. 
Training loss decreases for later target checkpoints in both Cold Start and Warm Start. For a fixed target, Warm Start also achieves lower loss with a closer anchor. For example, at target step 13,000, the final loss decreases from 0.289 to 0.284 as the anchor moves from step 10,000 to 12,000. These patterns are consistent with the benchmark results.

\section{Conclusion}
\label{sec:conclusion}

Evaluating post-training potential across pre-training checkpoints with SFT-then-Eval is costly, motivating us to study task vector reuse as a lower-cost alternative. Across four pre-training trajectories, direct transfer gives checkpoints post-training capabilities, but its score difference from SFT-then-Eval generally grows with anchor-target distance, while ranking consistency tends to improve with later anchors. To better understand and improve transfer, we analyze weight patterns and evaluate PCA-guided correction and Warm Start. PC1 Last Change most closely matches SFT-then-Eval among five correction methods on S1 and S4. In nine S1 anchor-target pairs, Warm Start reaches or exceeds the SFT-then-Eval score with an average of 22.0\% of the full target SFT budget, while increasing average ranking consistency from 0.39 to 0.43. 

\section{Contributions}
\label{sec:contributions}

\noindent\textbf{Authors}\,\, Haoran Que$^{1,2}$, Kai-Xuan Ding$^{3}$, Cheng Li$^{2}$, Xiaoqiang Xia$^{3}$, Yantao Du$^{2}$, Ge Zhang$^{4}$, Ke Shen$^{2,\ddagger}$, Shen Yan$^{2,\ddagger}$, Wei Ye$^{1,\corrauthicon}$, Shikun Zhang$^{1}$, and Y. Chai$^{2,\corrauthicon}$.

\noindent\textbf{Affiliations}\,\, $^{1}$Peking University, $^{2}$ByteDance Seed, $^{3}$ByteDance, $^{4}$Independent Researcher. \\
\small{$^{\corrauthicon}$corresponding author, $^{\ddagger}$supervisor.}

\noindent\textbf{Emails}\,\, \email{hrque25@stu.pku.edu.cn}; \email{wye@pku.edu.cn}.

Haoran Que proposed the PCA-based approach, conducted the analysis, extended the experimental study, designed and conducted the subsequent experiments, and drafted the manuscript. Kai-Xuan Ding conducted and wrote up the experiments in logit space. Cheng Li helped build the project infrastructure. Xiaoqiang Xia and Yantao Du contributed to project discussions. Ge Zhang contributed to discussions of the project ideas. Ke Shen and Shen Yan provided overall guidance and supervision. Shikun Zhang participated in discussions of the experiments. Wei Ye contributed to project discussions and idea development. Y. Chai proposed the overall project idea, led the project, and conducted the initial experiments.

\section*{Limitations and Future Work}
\label{sec:limitations}

Several directions remain for future work. First, our experiments use 2.5B models. Extending the analysis to models of different sizes would test whether task vector behavior and transfer performance generalize across scales, and whether results at one scale can help predict post-training performance at another. Second, our correction method uses only PC1 and a global parameter update. The effects of including additional principal components and applying layer-wise corrections remain unexplored. Third, benchmark scores can be noisy. We plan to evaluate perplexity on a fixed validation set as a more stable complementary signal and examine how well it reflects post-training performance.

\clearpage

\bibliographystyle{unsrtnat}
\bibliography{main}

\clearpage

\beginappendix

\section{Detailed Results}

Because we evaluate many benchmarks, the paper reports summary results.

\subsection{SFT-then-Eval}
\label{sec:app-sft-then-eval}

Table~\ref{tab:s1-s2-sft-eval} reports the SFT-then-Eval results for S1 and S2. The Overall score is the arithmetic mean of the SWE-bench Verified and Multi-SWE-bench Flash scores.
Table~\ref{tab:s3-s4-sft-eval} reports the SFT-then-Eval results for S3 and S4. The Overall score is the weighted average of the six category scores, with weights of 0.10 for general knowledge and factuality, 0.05 for multilingual, and 0.25 each for instruction following, reasoning, and code.

\begin{table}[h]
\centering
\small
\setlength{\tabcolsep}{6pt}
\begin{tabular}{rccc}
\hline
Step & Overall & SWE-bench Verified & Multi-SWE-bench Flash \\
\hline
\multicolumn{4}{l}{\textbf{S1}} \\
\hline
1,000  & 14.72 & 24.25 & 5.20 \\
2,000  & 16.06 & 25.50 & 6.61 \\
3,000  & 16.26 & 25.50 & 7.01 \\
4,000  & 14.55 & 23.29 & 5.81 \\
5,000  & 14.60 & 24.40 & 4.81 \\
6,000  & 16.63 & 27.86 & 5.41 \\
7,000  & 17.91 & 28.02 & 7.80 \\
8,000  & 19.28 & 30.92 & 7.63 \\
9,000  & 17.48 & 26.91 & 8.05 \\
10,000 & 18.84 & 30.26 & 7.41 \\
11,000 & 20.09 & 31.93 & 8.25 \\
12,000 & 20.08 & 31.53 & 8.63 \\
13,000 & 19.76 & 30.71 & 8.82 \\
14,000 & 19.69 & 29.55 & 9.82 \\
15,000 & 19.95 & 30.66 & 9.24 \\
\hline
\multicolumn{4}{l}{\textbf{S2}} \\
\hline
7,000  & 16.77 & 24.95 & 8.60 \\
9,000  & 19.16 & 29.29 & 9.02 \\
11,000 & 19.90 & 30.80 & 9.00 \\
13,000 & 20.98 & 31.93 & 10.04 \\
15,000 & 21.55 & 33.27 & 9.84 \\
\hline
\end{tabular}
\caption{SFT-then-Eval results for the code benchmarks in S1 and S2.}
\label{tab:s1-s2-sft-eval}
\end{table}

\begin{table}[h]
\centering
\small
\setlength{\tabcolsep}{5pt}
\begin{tabular}{rccccccc}
\hline
Step & Overall & General Knowledge & Factuality & Multilingual & Instruction Following & Reasoning & Code \\
\hline
\multicolumn{8}{l}{\textbf{S3}} \\
\hline
300   & 28.10 & 50.93 & 37.19 & 23.08 & 29.43 & 19.59 & 23.52 \\
900   & 28.14 & 50.17 & 37.57 & 22.56 & 29.92 & 19.28 & 23.77 \\
1,500 & 28.61 & 50.62 & 38.05 & 23.40 & 30.06 & 20.51 & 23.75 \\
2,100 & 28.73 & 50.42 & 38.30 & 21.92 & 29.90 & 21.58 & 23.58 \\
2,700 & 28.40 & 50.81 & 37.97 & 22.20 & 30.30 & 19.92 & 23.42 \\
3,300 & 28.79 & 51.23 & 37.10 & 23.20 & 30.52 & 21.10 & 23.57 \\
3,900 & 28.93 & 50.99 & 37.95 & 23.60 & 30.30 & 22.10 & 23.02 \\
4,500 & 29.19 & 50.91 & 37.00 & 23.24 & 30.32 & 21.76 & 24.88 \\
5,100 & 29.09 & 50.45 & 38.24 & 23.32 & 31.12 & 21.31 & 23.80 \\
5,700 & 29.24 & 51.42 & 37.64 & 22.64 & 30.69 & 21.39 & 24.74 \\
\hline
\multicolumn{8}{l}{\textbf{S4}} \\
\hline
2,000 & 17.67 & 23.42 & 20.11 & 16.20 & 16.97 & 8.55  & 24.50 \\
2,500 & 19.69 & 20.81 & 24.54 & 18.20 & 19.19 & 9.81  & 28.00 \\
3,000 & 20.91 & 26.64 & 22.71 & 18.00 & 17.71 & 11.10 & 31.50 \\
3,500 & 21.26 & 29.43 & 25.21 & 17.80 & 18.08 & 10.03 & 31.50 \\
4,000 & 21.91 & 28.51 & 26.47 & 18.40 & 18.08 & 10.39 & 33.50 \\
4,500 & 22.77 & 30.03 & 27.37 & 18.60 & 18.08 & 12.32 & 34.00 \\
5,000 & 23.52 & 32.86 & 29.23 & 20.00 & 17.71 & 13.03 & 34.50 \\
5,500 & 23.65 & 31.66 & 27.16 & 19.60 & 20.66 & 14.00 & 32.50 \\
6,000 & 23.08 & 33.41 & 27.39 & 21.40 & 19.93 & 9.81  & 34.00 \\
6,500 & 22.59 & 29.01 & 29.20 & 22.60 & 22.14 & 10.91 & 29.50 \\
7,000 & 23.28 & 30.95 & 33.08 & 21.00 & 21.40 & 10.90 & 31.00 \\
7,500 & 23.64 & 33.46 & 32.10 & 22.00 & 18.82 & 10.61 & 34.50 \\
\hline
\end{tabular}
\caption{SFT-then-Eval results across broad capabilities in S3 and S4.}
\label{tab:s3-s4-sft-eval}
\end{table}

\subsection{Direct Task Vector Transfer of S1}
\label{sec:s1-anchors}

Table~\ref{tab:s1-anchor-overall} reports the overall scores after transferring task vectors from each anchor checkpoint to later target checkpoints in S1.
Table~\ref{tab:s1-anchor-swebench} reports the corresponding SWE-bench Verified scores.
Table~\ref{tab:s1-anchor-multiswe} reports the corresponding Multi-SWE-bench Flash scores.

\begin{table*}[h]
\centering
\small
\setlength{\tabcolsep}{5pt}
\renewcommand{\arraystretch}{1.15}
\begin{tabular}{r|rrrrrrrrrr}
\hline
\multirow{2}{*}{Target step} & \multicolumn{10}{c}{Anchor step} \\
\cline{2-11}
& 3,000 & 4,000 & 5,000 & 6,000 & 7,000
& 8,000 & 9,000 & 10,000 & 11,000 & 12,000 \\
\hline
4,000  & 10.88 & -- & -- & -- & -- & -- & -- & -- & -- & -- \\
5,000  & 10.86 & 7.43 & -- & -- & -- & -- & -- & -- & -- & -- \\
6,000  & 4.62  & 6.97 & 11.93 & -- & -- & -- & -- & -- & -- & -- \\
7,000  & 9.72  & 9.94 & 13.32 & 12.85 & -- & -- & -- & -- & -- & -- \\
8,000  & 6.56  & 6.94 & 11.66 & 10.84 & 12.06 & -- & -- & -- & -- & -- \\
9,000  & 3.31  & 8.82 & 9.46  & 13.99 & 12.63 & 17.82 & -- & -- & -- & -- \\
10,000 & 5.81  & 12.57 & 13.52 & 15.34 & 16.86 & 18.45 & 18.38 & -- & -- & -- \\
11,000 & 3.81  & 7.70 & 14.08 & 12.61 & 16.14 & 18.49 & 17.41 & 16.21 & -- & -- \\
12,000 & 5.00  & 7.30 & 14.75 & 14.48 & 16.02 & 20.99 & 19.09 & 18.48 & 22.22 & -- \\
13,000 & 8.80  & 10.62 & 17.25 & 16.59 & 21.08 & 21.39 & 21.69 & 20.31 & 20.41 & 21.17 \\
14,000 & 5.60  & 8.40 & 14.50 & 15.95 & 20.00 & 21.17 & 20.68 & 19.74 & 20.35 & 21.98 \\
15,000 & 4.61  & 8.90 & 13.16 & 13.50 & 18.00 & 22.31 & 20.94 & 19.68 & 23.54 & 22.68 \\
\hline
\end{tabular}
\caption{Overall scores after task vector transfer in S1.}
\label{tab:s1-anchor-overall}
\end{table*}

\begin{table*}[h]
\centering
\small
\setlength{\tabcolsep}{5pt}
\renewcommand{\arraystretch}{1.15}
\begin{tabular}{r|rrrrrrrrrr}
\hline
\multirow{2}{*}{Target step} & \multicolumn{10}{c}{Anchor step} \\
\cline{2-11}
& 3,000 & 4,000 & 5,000 & 6,000 & 7,000
& 8,000 & 9,000 & 10,000 & 11,000 & 12,000 \\
\hline
4,000  & 17.54 & -- & -- & -- & -- & -- & -- & -- & -- & -- \\
5,000  & 17.91 & 12.25 & -- & -- & -- & -- & -- & -- & -- & -- \\
6,000  & 8.63  & 10.53 & 17.85 & -- & -- & -- & -- & -- & -- & -- \\
7,000  & 14.63 & 16.27 & 20.20 & 20.17 & -- & -- & -- & -- & -- & -- \\
8,000  & 10.71 & 12.07 & 18.51 & 17.57 & 19.71 & -- & -- & -- & -- & -- \\
9,000  & 5.21  & 14.83 & 16.10 & 22.41 & 20.12 & 28.25 & -- & -- & -- & -- \\
10,000 & 10.02 & 19.52 & 21.01 & 24.29 & 25.57 & 28.25 & 28.72 & -- & -- & -- \\
11,000 & 6.81  & 14.00 & 22.94 & 21.59 & 26.27 & 29.84 & 27.27 & 26.63 & -- & -- \\
12,000 & 8.00  & 12.80 & 22.65 & 23.71 & 26.79 & 31.16 & 30.25 & 28.78 & 34.42 & -- \\
13,000 & 13.80 & 16.63 & 25.85 & 26.57 & 32.70 & 33.00 & 31.82 & 30.52 & 31.52 & 32.39 \\
14,000 & 8.40  & 13.40 & 21.93 & 25.87 & 32.64 & 33.33 & 31.38 & 32.79 & 32.59 & 32.93 \\
15,000 & 6.01  & 14.20 & 19.28 & 22.18 & 26.68 & 34.63 & 32.67 & 31.57 & 36.67 & 33.20 \\
\hline
\end{tabular}
\caption{SWE-bench Verified scores after task vector transfer in S1.}
\label{tab:s1-anchor-swebench}
\end{table*}

\begin{table*}[h]
\centering
\small
\setlength{\tabcolsep}{5pt}
\renewcommand{\arraystretch}{1.15}
\begin{tabular}{r|rrrrrrrrrr}
\hline
\multirow{2}{*}{Target step} & \multicolumn{10}{c}{Anchor step} \\
\cline{2-11}
& 3,000 & 4,000 & 5,000 & 6,000 & 7,000
& 8,000 & 9,000 & 10,000 & 11,000 & 12,000 \\
\hline
4,000  & 4.21 & -- & -- & -- & -- & -- & -- & -- & -- & -- \\
5,000  & 3.80 & 2.60 & -- & -- & -- & -- & -- & -- & -- & -- \\
6,000  & 0.60 & 3.40 & 6.00 & -- & -- & -- & -- & -- & -- & -- \\
7,000  & 4.80 & 3.61 & 6.43 & 5.53 & -- & -- & -- & -- & -- & -- \\
8,000  & 2.40 & 1.80 & 4.80 & 4.10 & 4.40 & -- & -- & -- & -- & -- \\
9,000  & 1.40 & 2.80 & 2.82 & 5.56 & 5.14 & 7.38 & -- & -- & -- & -- \\
10,000 & 1.60 & 5.61 & 6.02 & 6.38 & 8.14 & 8.64 & 8.04 & -- & -- & -- \\
11,000 & 0.80 & 1.40 & 5.22 & 3.62 & 6.00 & 7.13 & 7.54 & 5.79 & -- & -- \\
12,000 & 2.00 & 1.80 & 6.84 & 5.25 & 5.24 & 10.81 & 7.93 & 8.18 & 10.02 & -- \\
13,000 & 3.80 & 4.60 & 8.65 & 6.60 & 9.46 & 9.78 & 11.55 & 10.10 & 9.30 & 9.94 \\
14,000 & 2.80 & 3.40 & 7.06 & 6.02 & 7.35 & 9.00 & 9.98 & 6.68 & 8.11 & 11.02 \\
15,000 & 3.21 & 3.60 & 7.04 & 4.82 & 9.32 & 9.98 & 9.20 & 7.79 & 10.41 & 12.16 \\
\hline
\end{tabular}
\caption{Multi-SWE-bench Flash scores after task vector transfer in S1.}
\label{tab:s1-anchor-multiswe}
\end{table*}

\clearpage

\subsection{L2 Norm of Task Vector and Pre-training weight update}
\label{app:weight-norms}

\begin{figure}[h]
    \centering
    \includegraphics[width=\textwidth]{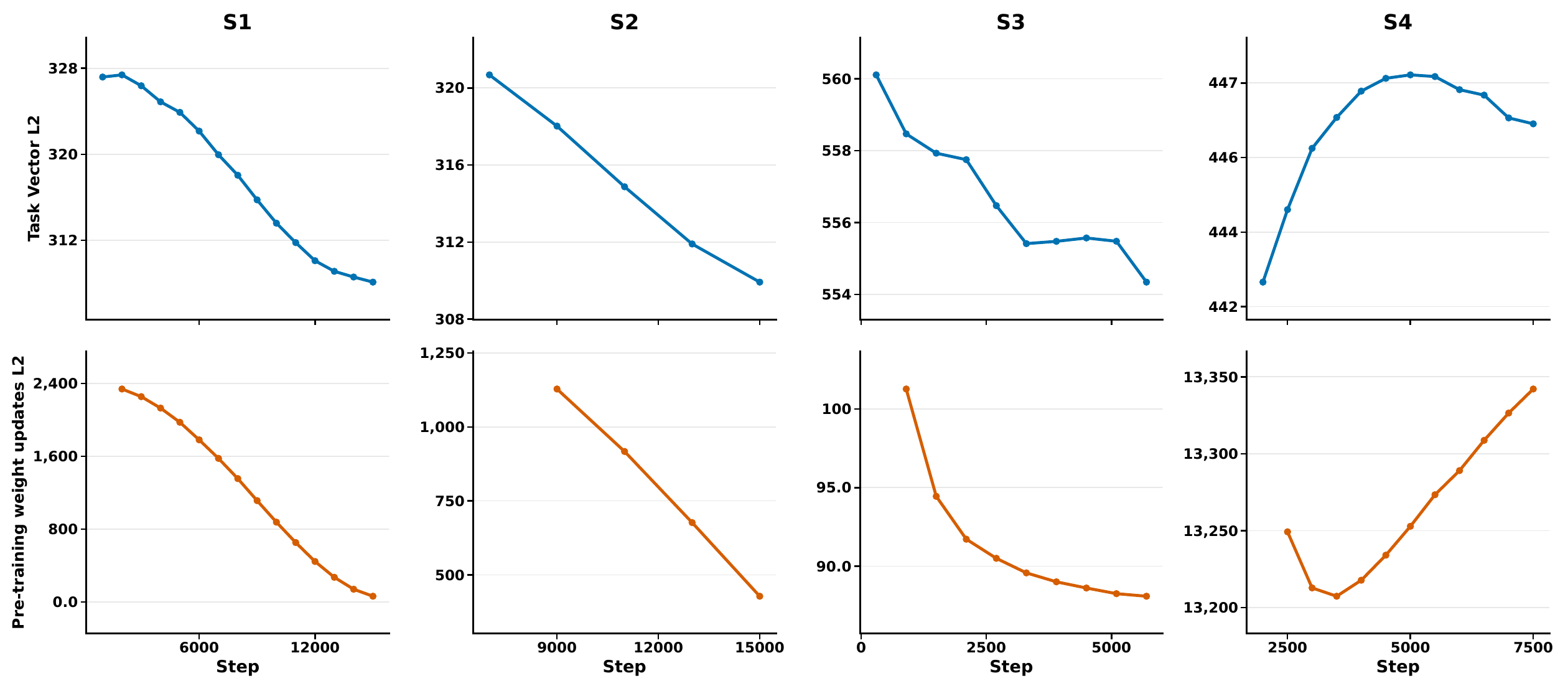}
    \caption{Raw L2 norms of the task vectors (top row) and pre-training weight updates (bottom row) across training steps in S1–S4. Each column corresponds to one setting.}
    \label{fig:abs-norm}
\end{figure}

For completeness, Figure~\ref{fig:abs-norm} reports the L2 norms of task vectors and pre-training weight updates on their original scale.

\subsection{Warm Start and Cold Start}
\label{sec:app-warm-cold}

\begin{table*}[h]
\centering
\small
\setlength{\tabcolsep}{5pt}
\begin{tabular}{lrrrrrrrrr}
\hline

& \multicolumn{9}{c}{SFT Step} \\
\cline{2-10}
& 1,000 & 2,000 & 3,000 & 4,000 & 5,000
& 6,000 & 7,000 & 8,000 & 8,583 \\
\hline
\multicolumn{10}{l}{\textbf{Cold Start}} \\
Target 10,000
& 12.09 & 14.00 & 16.72 & 17.46 & 18.39 & 19.26 & 18.54 & 19.37 & 18.84 \\
Target 11,000
& 11.03 & 16.39 & 17.02 & 17.55 & 17.08 & 20.06 & 19.07 & 19.60 & 20.09 \\
Target 12,000
& 12.97 & 16.94 & 17.88 & 17.88 & 22.00 & 19.84 & 20.43 & 21.21 & 20.08 \\
\hline
\multicolumn{10}{l}{\textbf{Warm Start}} \\
10,000 $\rightarrow$ 11,000
& 18.49 & 19.96 & 19.09 & 21.08 & 19.60 & 21.20 & 20.88 & 20.33 & 18.71 \\
10,000 $\rightarrow$ 12,000
& 18.90 & 20.90 & 21.08 & 21.03 & 22.96 & 21.18 & 20.22 & 23.65 & 22.27 \\
10,000 $\rightarrow$ 13,000
& 20.30 & 19.80 & 19.54 & 20.79 & 21.94 & 21.87 & 21.40 & 23.17 & 21.97 \\
11,000 $\rightarrow$ 12,000
& 19.20 & 21.41 & 20.68 & 20.35 & 19.89 & 21.00 & 21.98 & 22.09 & 20.37 \\
11,000 $\rightarrow$ 13,000
& 19.46 & 19.82 & 20.11 & 20.45 & 20.82 & 22.35 & 21.68 & 20.66 & 21.60 \\
11,000 $\rightarrow$ 14,000
& 18.64 & 21.15 & 20.59 & 22.39 & 22.96 & 20.64 & 20.90 & 21.48 & 22.96 \\
12,000 $\rightarrow$ 13,000
& 20.28 & 21.04 & 20.49 & 18.80 & 22.31 & 18.48 & 20.73 & 21.03 & 21.38 \\
12,000 $\rightarrow$ 14,000
& 19.56 & 22.14 & 22.14 & 24.98 & 19.33 & 20.88 & 22.64 & 22.58 & 20.62 \\
12,000 $\rightarrow$ 15,000
& 20.24 & 23.45 & 21.46 & 22.15 & 22.81 & 22.45 & 21.93 & 22.05 & 23.20 \\
\hline
\end{tabular}
\caption{Overall scores during Cold Start and Warm Start SFT in S1. Overall is the arithmetic mean of the SWE-Bench Verified and Multi-SWE-bench Flash scores, reported as a percentage. The final column shows the score after 8,583 SFT steps.}
\label{tab:s1-cold-warm-overall}
\end{table*}

\section{Additional Weight Space Analysis}
\label{sec:app-weight-analysis}

For two consecutive checkpoints at steps $s_i$ and $s_{i+1}$, we define the \textbf{task vector change} as
\begin{equation}
\Delta \tau_i
=
\tau_{s_{i+1}} - \tau_{s_i}.
\end{equation}
We measure the cosine similarity between task vector changes from two checkpoint intervals as
\begin{equation}
c_{ij}^{\Delta \tau}
=
\frac{
\left\langle \Delta \tau_i, \Delta \tau_j \right\rangle
}{
\left\|\Delta \tau_i\right\|_2
\left\|\Delta \tau_j\right\|_2
}.
\end{equation}

\begin{figure*}[h]
    \centering
    \includegraphics[width=\textwidth]{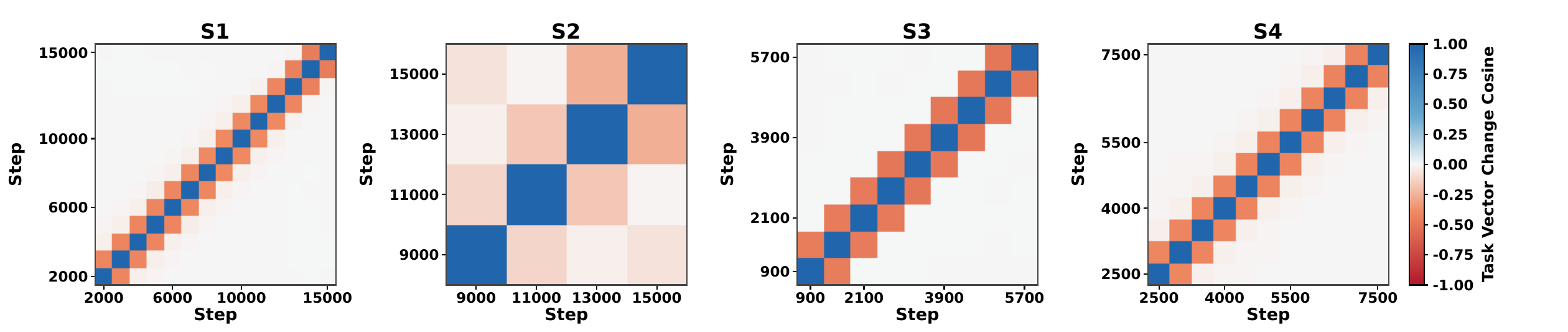}
    \caption{Pairwise cosine similarity between task vector changes across consecutive checkpoint intervals in S1--S4. Each change is indexed by the ending step of its interval.}
    \label{fig:weight-tv-change-heatmap}
\end{figure*}

Figure~\ref{fig:weight-tv-change-heatmap} shows that task vector changes have little directional persistence. In S1 and S4, the cosine similarity between consecutive task vector changes fluctuates around \(-0.42\). When two changes are separated by two checkpoint intervals, their cosine similarity is close to zero. This pattern suggests that task vector changes contain substantial local fluctuation or noise, rather than following a stable direction over time.

For each layer $l$, let $\tau_{s_i}^{(l)}$ denote the task vector restricted to that layer. We define the layer-wise cosine similarity between task vectors from two consecutive checkpoints, $s_i$ and $s_{i+1}$, as
\begin{equation}
c_{i,l}^{\mathrm{TV}}
=
\frac{
\left\langle \tau_{s_i}^{(l)}, \tau_{s_{i+1}}^{(l)} \right\rangle
}{
\left\|\tau_{s_i}^{(l)}\right\|_2
\left\|\tau_{s_{i+1}}^{(l)}\right\|_2
}.
\end{equation}

\begin{figure*}[h]
    \centering
    \includegraphics[width=\textwidth]{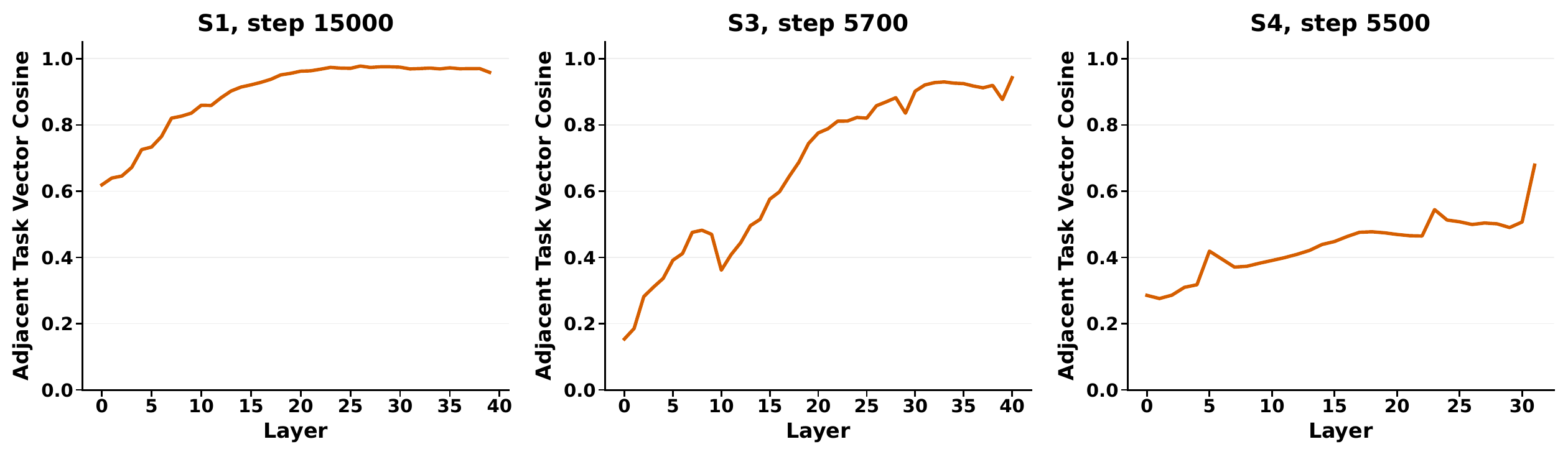}
    \caption{Layer-wise cosine similarity between task vectors from adjacent checkpoints in three selected examples. The step in each panel denotes the later checkpoint in the pair.}
    \label{fig:layer-wise-tv-cosine}
\end{figure*}

Figure~\ref{fig:layer-wise-tv-cosine} shows three examples from S1, S3, and S4. In all three examples, the cosine similarity between adjacent task vectors generally increases with layer depth, despite local fluctuations. This indicates greater directional alignment between adjacent task vectors in later layers in these examples. 
This layer-wise pattern suggests that incorporating layer-specific information into task vector transfer may be a promising direction for future work.

\clearpage
\section{Detailed Logit Space Analysis}
\label{sec:app-logits}

\paragraph{Evaluation Metrics.}
We compare two models on identical prefixes from the fixed set of SWE traces. At each position,
let $C_i$ denote the top 200 candidate tokens of model $i$. The shared set is $C=C_1\cap C_2$.

\textbf{Top-200 Overlap.}
We compute overlap at each position as
\begin{equation}
    \label{eq:tape-logits-overlap}
    O_{200}=\frac{|C|}{200}.
\end{equation}

\textbf{JS Divergence.}
We consider positions with at least two shared candidates. Let $z_i(v)$ denote the logit of token
$v$ under model $i$. The distributions on $C$ and their mean are
\begin{equation}
    \label{eq:tape-logits-normalization}
    P_i(v)=\frac{\exp(z_i(v))}{\sum_{u\in C}\exp(z_i(u))},
    \qquad M(v)=\frac{P_1(v)+P_2(v)}{2}.
\end{equation}
The JS divergence in bits is
\begin{equation}
    \label{eq:tape-logits-js}
    D^{\mathrm{JS}}=\frac{1}{2}\sum_{i=1}^{2}\sum_{v\in C}P_i(v)
        \log_2\!\left(\frac{P_i(v)}{M(v)}\right).
\end{equation}

\begin{figure}[!htbp]
    \centering
    \includegraphics[width=.96\linewidth]{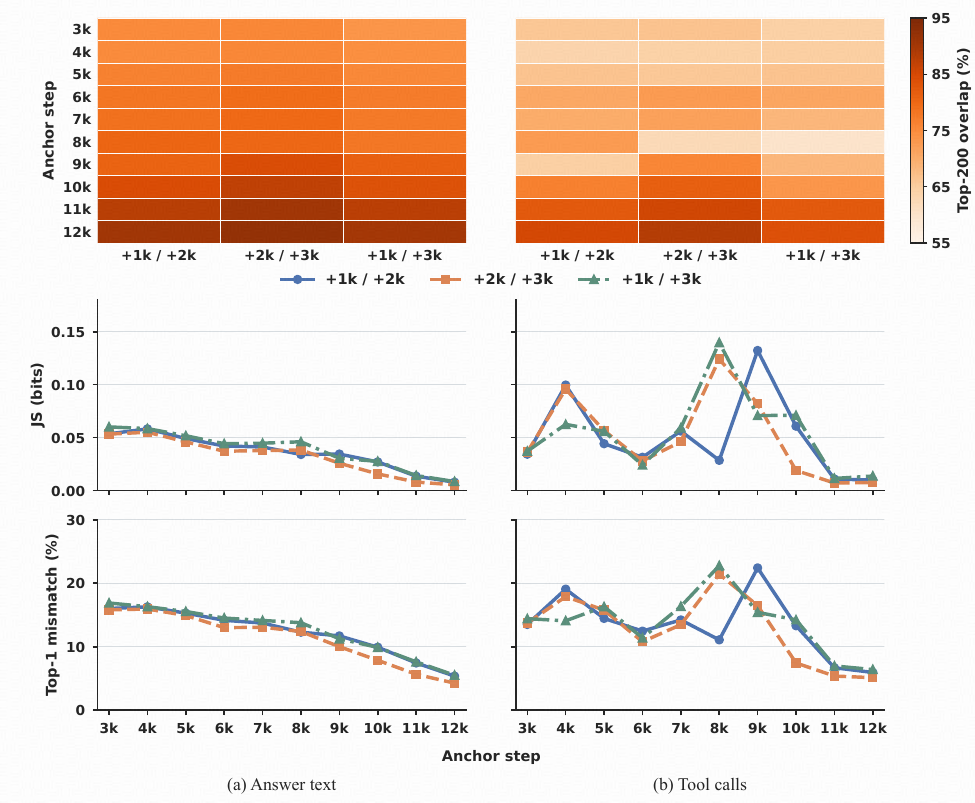}
    \caption{Top-200 overlap, JS divergence, and top-1 mismatch in S1 for (a) answer text and
    (b) tool calls.}
    \label{fig:tape-logits-trend}
\end{figure}

\textbf{Top-1 Mismatch.}
Let $v_i^\star$ denote the first-ranked token of model $i$. We record a mismatch using
\begin{equation}
    \label{eq:tape-logits-top1-mismatch}
    I_{\mathrm{mis}}=\mathbf{1}[v_1^\star\ne v_2^\star].
\end{equation}

For a metric $m$, let $J_\tau$ denote the eligible positions in trajectory $\tau$, and let
$\mathcal{T}$ denote the trajectories with nonempty $J_\tau$. We average positions within each
trajectory, then weight trajectories equally.
\begin{equation}
    \label{eq:tape-logits-trajectory-mean}
    \overline{m}=\frac{1}{|\mathcal{T}|}\sum_{\tau\in\mathcal{T}}
        \frac{1}{|J_\tau|}\sum_{j\in J_\tau}m_{\tau j},
\end{equation}
where $m_{\tau j}$ is the metric value at position $j$ of trajectory $\tau$.
For pooled results, $J_\tau$ contains the eligible positions in both answer text and tool calls.
To report the groups separately, we restrict $J_\tau$ to the corresponding group before averaging.

\begin{figure}[!htbp]
    \centering
    \includegraphics[width=\linewidth]{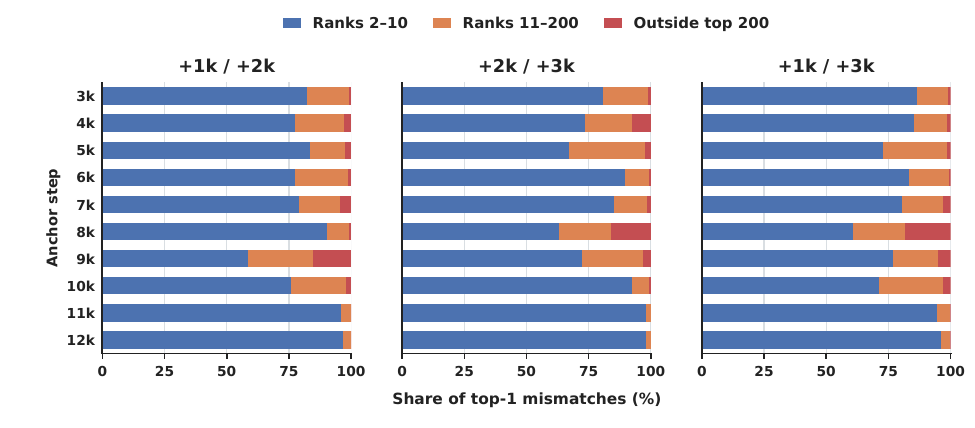}
    \caption{Rank of the later target's first choice in the earlier target's list at tool call
    positions with different first choices. Each share is the trajectory-averaged rate for its
    rank group divided by the top-1 mismatch rate.}
    \label{fig:tape-logits-first-choice-rank}
\end{figure}

\paragraph{Trends Across Anchors.}
The labels $+1\mathrm{k}$, $+2\mathrm{k}$, and $+3\mathrm{k}$ denote target checkpoints 1,000,
2,000, and 3,000 pre-training steps after the anchor. Each pair label compares transfers from
that same anchor to the two indicated targets. Figures~\ref{fig:tape-logits-trend} and
\ref{fig:tape-logits-first-choice-rank} use the eligible trajectories shared by the two models in
each target pair. The summaries in Figure~\ref{fig:tape-logits-overview}(a) and (b) use trajectories
common to all three models at each anchor and average the three target pairs.

Figure~\ref{fig:tape-logits-trend}(a) shows that all three target pairs for answer text generally
have higher overlap, lower JS divergence, and lower top-1 mismatch at later anchors.
Tool call agreement fluctuates more across earlier and intermediate anchors in
Figure~\ref{fig:tape-logits-trend}(b). At the last two anchors, tool call JS and top-1 mismatch
are low across all three pairs.

In every pair in Figure~\ref{fig:tape-logits-first-choice-rank}, most new first choices already
rank among the earlier target's top ten. This pattern is strongest at the last two anchors.
At anchors 8,000 and 9,000, the pair with the highest tool call JS also has the largest share
of new first choices from outside the earlier target's top 200.

\begin{figure}[!htbp]
    \centering
    \includegraphics[width=\linewidth]{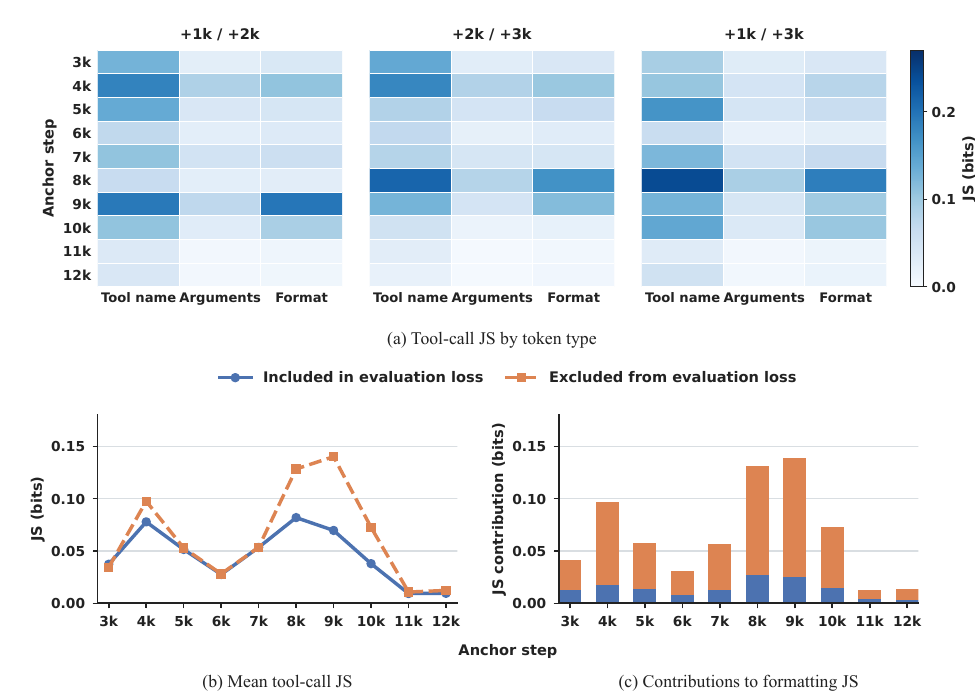}
    \caption{Tool call JS divergence by token type and inclusion in the evaluation loss.
    Panel (c) shows contributions to mean formatting divergence.}
    \label{fig:tape-logits-positions}
\end{figure}

\paragraph{Tool Call Positions.}
Figure~\ref{fig:tape-logits-positions}(a) shows that JS divergence is generally highest for tool
names and lowest for arguments. We use the original loss masks from the SWE traces to separate
tool call positions included in the evaluation loss from those excluded.
Figure~\ref{fig:tape-logits-positions}(b) and (c) average the three pairs at each anchor on their
shared trajectories with verified masks. In panel (c), each group's contribution within a
trajectory is its sum of formatting JS values divided by the number of formatting positions
with defined JS across both groups.

Figure~\ref{fig:tape-logits-positions}(b) shows that tool call JS falls at later anchors in both
loss groups. The decline at positions included in the loss also holds in comparisons using
shared trajectories across anchors. Figure~\ref{fig:tape-logits-positions}(c) shows that positions
excluded from the loss account for most formatting JS throughout the observed range.

\paragraph{Agreement and Benchmark Scores.}
We match checkpoints between the benchmark and logit evaluations. SWE-bench Verified gaps are
absolute differences in mean success rates on tasks for which both models have five completed runs.

\begin{figure}[!htbp]
    \centering
    \includegraphics[width=\linewidth]{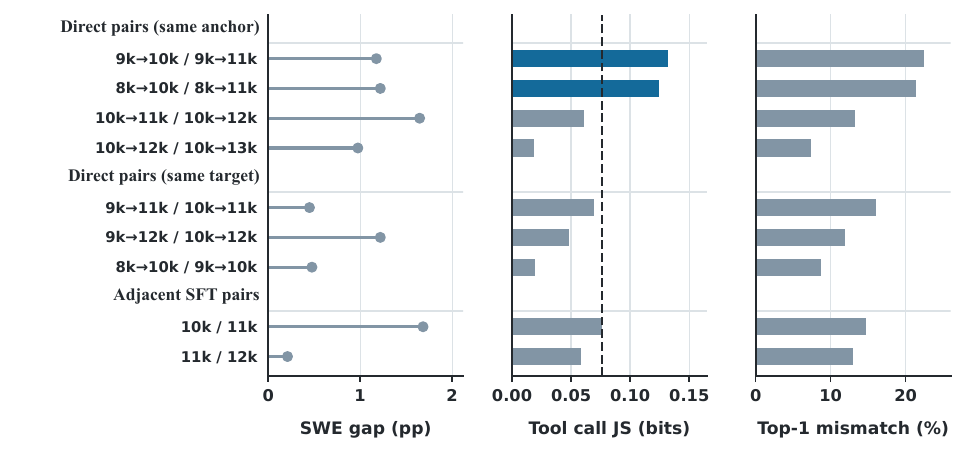}
    \caption{Prediction differences for Direct pairs and adjacent SFT pairs with similar SWE-bench
    Verified scores at later steps. Direct and SFT denote direct task vector transfer and SFT-then-Eval,
    respectively. Rows within each group are ordered by decreasing tool call JS divergence.
    The dashed line marks the maximum tool call JS divergence among adjacent SFT-then-Eval pairs.}
    \label{fig:tape-logits-score-overview}
\end{figure}

We consider pairs with both targets at or above step 10,000. Of the 14 Direct pairs with a
shared anchor or target, seven have observed score gaps of at most two percentage points.
Figure~\ref{fig:tape-logits-score-overview} shows these seven pairs and the two adjacent
SFT-then-Eval pairs that meet the same conditions in separate groups. The SFT reference uses
adjacent checkpoints from step 6,000 to 12,000.

Among the Direct pairs in Figure~\ref{fig:tape-logits-score-overview}, similarly small
SWE-bench Verified score gaps accompany a wide range of tool call JS and top-1 mismatch.
The pairs above the adjacent SFT JS reference also have the highest mismatch rates.

\clearpage
\FloatBarrier

\end{document}